\documentclass{analogtransportams}
\usepackage[T1]{fontenc}
\usepackage{courier}
\usepackage[utf8]{inputenc}
\usepackage[letterpaper,margin=1in]{geometry}
\usepackage{booktabs,tabularx,array}
\usepackage{anyfontsize}
\usepackage{subcaption}
\usepackage{tikz}
\usepackage[inline]{enumitem}
\usepackage{setspace}
\usetikzlibrary{arrows.meta,positioning,calc}
\usepackage{hyperref}
\hypersetup{hidelinks}
\usepackage{placeins}
\usepackage{needspace}

\providecommand{\doi}[1]{\url{https://doi.org/#1}}

\makeatletter
\renewcommand{\p@subsection}{\thesection}
\newcommand{\configureappendix}[1]{%
  \renewcommand{\theHsubsection}{#1.\arabic{subsection}}%
  \def\p@subsection{#1.}%
  \phantomsection
  \def\@currentlabel{#1}%
  \def\@currentlabelname{Appendix #1}%
}
\makeatother
\AtBeginDocument{\nolinenumbers\let\internallinenumbers\relax}
\usepackage{etoolbox}
\makeatletter
\patchcmd{\@maketitle}{\vglue61pt}{\vglue8pt}{}{}
\patchcmd{\@maketitle}{\vfill\thanksloop\dothanks\eject}{\vskip12pt}{}{}
\patchcmd{\@maketitle}{\ifdraft\newpage\fi}{\ifdraft\thanksloop\dothanks\fi}{}{}
\makeatother
\newcommand{\tablefont}{\fontsize{10.5}{12.5}\selectfont}
\newcolumntype{L}[1]{>{\raggedright\arraybackslash}p{#1}}
\newcolumntype{Y}{>{\raggedright\arraybackslash}X}

\graphicspath{{}}
\newcommand{\atmomorph}{AnaMorph}
\hypersetup{pdftitle={AnaMorph: Efficient Analog-Initialized Latent Transport for Spatially Coherent Probabilistic Downscaling from Global to Kilometer Scales},pdfauthor={Ophélia Miralles, John Bjørnar Bremnes, and Aram Farhad Shafiq Salihi}}

\title{\atmomorph: Analog-Initialized Latent Transport for Probabilistic\\
Downscaling across Regional Domains}
\authors{Oph{\'e}lia Miralles\aff{a}\correspondingauthor{Oph{\'e}lia Miralles,
Norwegian Meteorological Institute, Oslo, Norway; ophelia.miralles@met.no}, John Bj{\o}rnar Bremnes\aff{a}, and
Aram Farhad Shafiq Salihi\aff{a}}
\affiliation{\aff{a}{Norwegian Meteorological Institute, Oslo, Norway}}

\abstract{Operational global forecasts preserve synoptic evolution but do not
resolve kilometre-scale regional structure. We introduce \atmomorph{}, an
analog-initialized transport model that retrieves complete historical regional
residuals from similar global states and adapts them to the current conditions. Atmospheric
residuals are represented on a compressed latent space, where the generative model is trained, then a shared decoder reconstructs fields on the native grid using high-resolution terrain and land-cover information,
including elevation, roughness, water, vegetation and urban fractions.
We train the same model over several regional
analysis datasets across Europe with different geometries, resolutions and
update frequencies. Individual members sampled from the analog bank recover organized frontal,
orographic and convective structures while remaining consistent with the
large-scale circulation. The complete training
chain uses $\approx 3{,}840$ GPU-hours over approximately 30 accumulated hours of wall
time, and a 20-member regional ensemble takes less than five minutes to generate on one GPU. \atmomorph{}
provides a fast route from operational global forecasts to probabilistic,
analysis-like regional fields across heterogeneous European domains.}

\begin{document}
\begingroup
\setstretch{1.14}
\maketitle
\thispagestyle{headings}
\par\vspace{1em}

\statement
Kilometre-scale ensembles are useful for weather services, aviation and renewable-energy forecasting, but generating many atmospheric variables over large regional grids remains expensive. \atmomorph{} starts each ensemble member from a historical regional weather pattern associated with similar large-scale conditions and adapts it to the current IFS forecast in a compressed representation. The model generates spatially coherent atmospheric fields over the full regional domain and uses the same learned weights across several European grids. It offers a practical way to derive regional probabilistic products from routinely available operational forecasts.

\par\endgroup
\clearpage
\section{Introduction}
Global numerical weather prediction describes the synoptic-scale state well,
but cannot explicitly resolve all of the local structures required by
regional applications. Coastlines, mountains and land cover organize local
wind, temperature and precipitation, and several fine-scale states can be
compatible with the same coarse forecast. Downscaling provides a way to
recover regional detail, but information from the large-scale state does not
uniquely determine it: several kilometer-scale realizations can be compatible
with the same forecast. A complete downscaling model should thus retain the
large-scale forecast, add locally plausible detail and represent the remaining
uncertainty as an ensemble, ideally with consistent behaviour across variables and
pressure levels. For regional applications, the predictive distribution must
also describe how uncertainty varies jointly across locations and atmospheric
variables. Downscaling the residual state, i.e., the difference between a global interpolated field and high-resolution regional data, is common in weather applications \citep{lebrazidec2026anemoiD2}.
In this work, we also represent the regional state as a residual with a global background. 

Graph neural networks have been used for regional forecasting and
nowcasting
\citep{nipen2024regional,smith2026bridgingshortmediumrangeweather,
miralles2026ainca,miralles2026pointwisepointlessmultimodalablation}. Spectral
objectives and probabilistic scores can reduce the smoothing of uncertain
small-scale features
\citep{nordhagen2025,lang2024aifscrps,
taggart2026equitablescoringfunctionsoptimal}. However, in many forecasting
applications, the input already contains a high-resolution regional
state from which local structures can evolve. In global-to-regional downscaling, the model must
be able to create fine-grained features from the coarse atmospheric state and regional geography.

Generative deep-learning models provide a way to create this missing regional
detail from a stochastic initial state. In weather applications, adversarial
models supplied with topography have been shown to recover local variability
in wind and precipitation
\citep{leinonen2020stochastic,miralles2022downscaling}. Diffusion models such
as CorrDiff (CNN-based) \citep{mardani2025corrdiff} and Anemoi-D2
(graph-based) \citep{lebrazidec2026anemoiD2} have recently been applied to
weather and climate downscaling. Flow matching has also been used for
spatially coherent multivariate postprocessing at station locations
\citep{landry2026flowmatching}, while generative climate emulators are
increasingly evaluated for their representation of extreme-event likelihoods
\citep{manshausen2026extremes}. Standard diffusion begins from Gaussian noise
and learns the distributions and spatial organization of the unresolved
weather fields. Diffusion and flow matching can both be
viewed as \emph{transport models}: learned dynamics move a source probability
distribution towards a target distribution
\citep{albergo2024couplings,albergo2025stochastic}. Diffusion uses denoising
dynamics and admits a deterministic probability-flow formulation, while flow
matching learns the velocity field of a prescribed probability path
\citep{lipman2023flowmatching}.
Generating a multilevel atmospheric state directly on a
million-point regional grid would be computationally expensive;
convolutional models can reduce this cost by operating on patches, but
patchwise generation may disrupt spatial structures at patch boundaries. We
opt for graph-based models throughout this study because they adapt readily to
different regional grids and are widely used in weather modelling. The
generative graph model is trained in latent space to alleviate the
computational constraints.

The key idea of the proposed stochastic model is to start the generation from a historically observed regional
weather pattern. We simply call a historical state an \emph{analog} when its global state resembles the current one. Conventional analog ensembles use
retrieved historical outcomes directly as predictions
\citep{dellemonache2013analog}; retrieval-augmented generators generally use
them as conditioning information or memory
\citep{blattmann2022retrieval,sheynin2023knn}. Here, each complete historical
regional residual initializes one member, and a learned probability flow
adjusts it to the current global state. Analog retrieval thus provides an empirical source distribution of meteorologically similar cases, and the transport model tries to adapt each retrieved residual to the current weather situation. We use
conditional flow matching for this adjustment and refer to the resulting model
as \emph{flow matching} or \emph{analog transport} throughout. For computational efficiency, we train the generative model in a shared spatial--factor latent space, obtained by reducing the atmospheric variables to a smaller set of principal components and projecting their spatial fields onto a 100,000-node mesh. Then, we use a graph-based decoder to reproject the transported latent to the original grid with high-resolution static context.

We evaluate the resulting system, \atmomorph{}, in two complementary settings.
A controlled single-domain source ablation compares matched analog, random
historical and Gaussian initialization using the same transport architecture
and training budget, followed by a comparison with CorrDiff and a
full-grid diffusion model on the same regional task. The multi-domain
experiments then test current-background reconstruction and learned transport
with shared weights across regional products with different grids and sampling
frequencies, extending the earlier single-domain evaluation
\citep{miralles2026analogtransport}. Access to regional archives through the
Destination Earth DE\_376 project (Configurable Regional AI Modelling
Capability) allows us to include a broader range of weather situations and
regional geography in shared-weight training. Together these archives provide
a richer collection of historical scenarios across the participating domains;
retrieval remains specific to each regional dataset and sampling frequency.
The experiments test joint training across these products; transfer to unseen
regional grids is not evaluated here. Appendix~\ref{app:temporal} examines
additional input history and forecast-conditioned regional sequences.

Section~\ref{sec:overview} gives an overview of the method.
Sections~\ref{sec:data}--\ref{sec:latent} describe the data and latent
representation, followed by retrieval, transport and native-grid reconstruction
in Sections~\ref{sec:retrieval}--\ref{sec:decoder}. Section~\ref{sec:verification}
defines the main verification metrics. Multi-domain results, the controlled
single-domain benchmark and computational costs follow.
Appendix~\ref{app:member-ranking} contains the individual-member assessment
and target-free candidate ranking at inference;
Appendix~\ref{app:temporal} contains the history and trajectory experiments.

\section{Downscaling framework and data representation}
\label{sec:representation}

\subsection{Method overview}
\label{sec:overview}
\begin{figure}[ht!]
\centering
\includegraphics[width=0.95\linewidth]{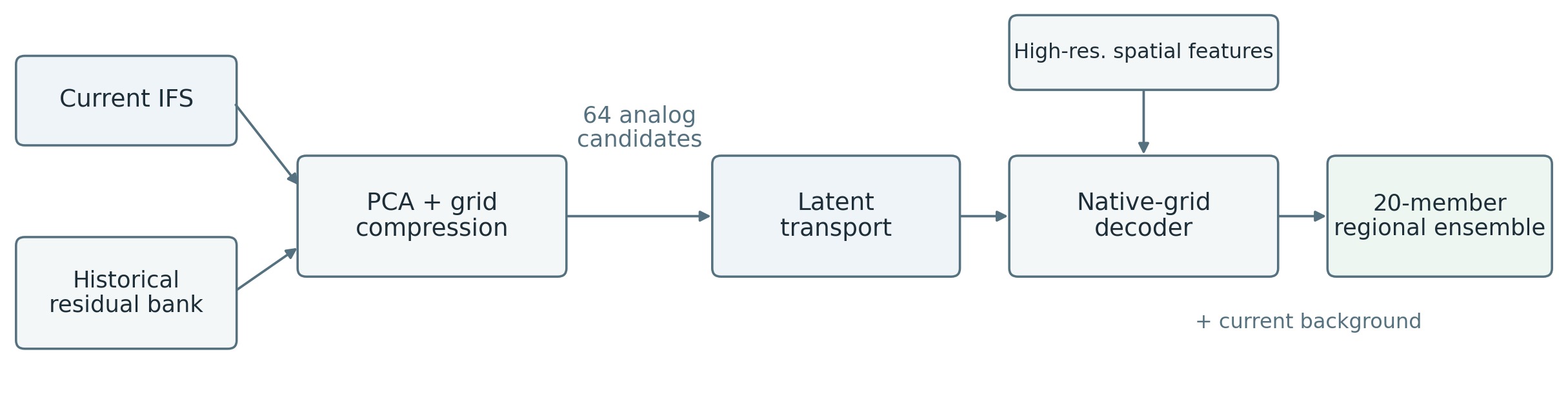}
\caption{Overview of \atmomorph{}. Historical residuals are compressed by PCA
and grid projection, then transported under the current global conditions.
The decoder receives high-resolution geographic features during native-grid
reconstruction.}
\label{fig:method-overview}
\end{figure}

Figure~\ref{fig:method-overview} summarizes the five steps of \atmomorph{}.
First, the current global state is interpolated to the target regional grid
and used as the common large-scale background for all ensemble members.
Second, a compact description of this state is compared with descriptions of
historical global states in the training archive, each paired with the regional
residual observed at the same valid time. Third, the 64 nearest historical
cases form the candidate set, from which the target-free ranker selects 20
distinct cases. Separate atmospheric and precipitation transport models then
adjust each selected residual to the current global conditions. Finally, the
graph-based decoder reconstructs the atmospheric correction using
high-resolution regional context, while precipitation is returned to the
native grid by fixed interpolation. Both corrections are added to their
current global backgrounds.

\subsection{Global and regional data}
\label{sec:data}
\begin{figure}[ht!]
\centering
\includegraphics[width=\linewidth]{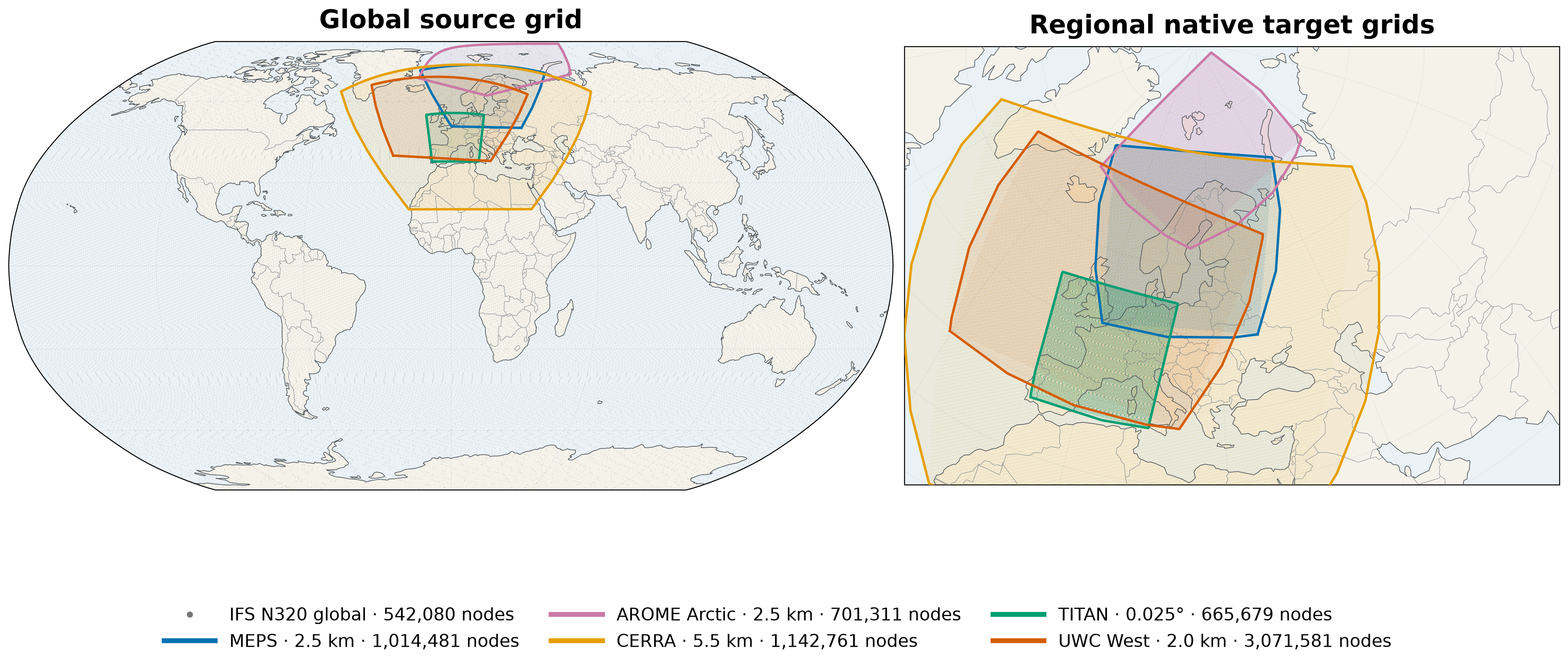}
\caption{Global input and regional training domains. The left panel shows the global source grid together with the extent of the five regional configurations,
and the right panel shows their native grids over Europe. The same global
representation is used for every product, while interpolation, spatial meshes
and native-grid reconstruction follow the geometry of each regional dataset.}
\label{fig:training-domains}
\end{figure}

Global inputs are extracted from the operational forecast archive of
the European Centre for Medium-Range Weather Forecasts (ECMWF) Integrated
Forecasting System (IFS) on the reduced Gaussian grid N320 corresponding to approximately 31 km spatial resolution.
Unless another resolution is stated, ``IFS'' denotes the N320
reduced-Gaussian representation. 
The regional data come from five operational or reanalysis products whose
domains and native grids are shown in Figure~\ref{fig:training-domains}. The
MetCoOp Ensemble Prediction System (MEPS) \citep{MEPS2026} is the Nordic forecasting system
developed through the Meteorological Cooperation on Operational Numerical
Weather Prediction. MEPS and AROME (Applications of Research to
Operations at Mesoscale) Arctic are configurations of
HARMONIE--AROME, the limited-area forecasting system developed within the
HIRLAM--ALADIN collaboration \citep{muller2017,frogner2019a}. MEPS provides both
hourly forecasts and six-hourly analyses, and AROME Arctic
six-hourly analyses are available over northern Norway, Svalbard and the surrounding Arctic
seas. The Copernicus European Regional Reanalysis (CERRA) provides six-hourly
atmospheric fields over Europe at 5.5-km spacing \citep{cerra2024}. TITAN (Training Inputs and Targets from AROME for Neural Networks), provides hourly
AROME analyses over France \citep{meteofrance_titan}. United Weather Centres
West (UWC-West) is a three-hourly HARMONIE--AROME analysis covering
western Europe and the nearby North Atlantic \citep{darcy2025uwcwest}. Figure~\ref{fig:training-domains} shows the common global input and the five
regional grids used for training. The regional datasets differ in spatial
coverage, resolution, sampling frequency and available variables. 

\subsection{Metadata equivalence and PCA reduction}
\label{sec:pca}
Before training, each regional field is described by its metadata, including the physical variable,
vertical coordinate, units and temporal definition. The temporal definition
distinguishes instantaneous fields from accumulations, averages, maxima and
minima, and includes the corresponding time interval. Fields with the same
metadata use a common channel across the regional datasets, and an
availability mask records which field is provided by which dataset.

For every atmospheric variable, we build a background from the
corresponding global variable.  Instantaneous fields are paired at the same valid time. Variables
that summarize a period (accumulated, averaged, maximum and minimum fields) must also have matching start and end times. When IFS provides the same variable at the required
level, we interpolate it horizontally to the native regional nodes using the
four nearest points on the spherical N320 grid, weighted by inverse squared
chord distance. We refer to this interpolation as IDW4 throughout the study.
The regional residual for variables with an exact metadata match from IFS is simply the difference between the regional field and this
interpolated global background.

Some regional pressure levels lie between those available in the IFS archive.
We first apply IDW4 to the two surrounding IFS fields and then interpolate the
result linearly in log-pressure:
\begin{equation}
\widetilde x(p)
=(1-\lambda)\widetilde x(p_0)+\lambda\widetilde x(p_1),
\qquad
\lambda=
\frac{\log p-\log p_0}{\log p_1-\log p_0},
\label{eq:vertical-interpolation}
\end{equation}
where $\widetilde x$ denotes the horizontally interpolated IFS field and
$p_0$ and $p_1$ bracket the regional level $p$. Fields defined on
height levels are interpolated linearly in physical height, while model-level
fields use the model-level coordinate. When a regional level lies outside the
vertical range available from IFS, we use the nearest compatible global level.
The 100-m wind components in UWC-West, for example, use the corresponding
10-m IFS winds as their large-scale background. Vertical interpolation also
provides backgrounds for the additional TITAN pressure levels of specific
humidity, temperature, horizontal and vertical wind, and geopotential.

A variable is metadata-equivalent when it represents the same physical quantity as a variable available in the IFS dataset, with compatible
units, vertical coordinates and temporal aggregation. The global archive used
in this study contains no metadata-equivalent fields corresponding to TITAN's cloud, rain, snow,
ice and graupel water species. It also provides specific humidity instead of
pressure-level relative humidity, whose calculation would require an
additional conversion using temperature and pressure. These TITAN variables
are excluded from the current target set.

After matching the regional variables to their global metadata equivalent, the
atmospheric variable set contains 160 distinct fields across the five regional
datasets. The
shared PCA basis is fitted using the training periods listed in
Table~\ref{tab:data-splits}.
For a given regional dataset and atmospheric field, we first compute the
residual between the regional value and its interpolated IFS counterpart.
We then normalize this residual using the mean and standard deviation estimated
for that field in that regional training dataset. The same variable can have
different residual distributions across datasets because their native
resolution, data-assimilation system, orography and effective spatial
smoothing differ. Using one scale for all products would give disproportionate
weight to datasets with larger residual variance (e.g. UWC-West in this study). Product-specific
normalization gives each dataset comparable influence when fitting the shared
PCA basis.

For each pair of atmospheric fields, (e.g. 850-hPa temperature, zonal wind), we estimate the covariance using training samples from
the regional datasets that provide both fields. Repeating this calculation
over all available field pairs gives the covariance matrix used to fit the
shared PCA basis. Pairwise missingness can make the assembled
correlation matrix slightly indefinite, so negative eigenvalues are clipped
and the matrix is renormalized to a positive-semidefinite correlation matrix.
The shared loading matrix is then applied together with the availability mask
for each dataset. We retain 71 factors from the 160 fields, which explain
$\approx 90\%$ of the pooled standardized variance and at least $89.5\%$ within each
regional dataset. During reconstruction,
the decoder applies the mean and standard deviation associated with the
requested domain and field.

\subsection{Data splits}
\label{sec:data-splits}
We use the term \emph{case} for one sampled block of consecutive regional
states. A case contains between two and seven time steps at the native
frequency of the regional product, as listed in Table~\ref{tab:data-splits}.
Keeping these states together prevents neighbouring times from being assigned
to different data splits or counted as independent samples. 
\begin{table}[t]
\centering
\fontsize{10}{10.2}\selectfont
\begin{tabularx}{\linewidth}{@{}L{1.85cm}L{0.8cm}L{1.0cm}YYY L{1cm}@{}}
\toprule
Regional data & Freq. & Times per case &
Training window (cases) &
Validation window (cases) &
Test window (cases) &
Total cases / states \\
\midrule
MEPS forecast &
1 h & 7 &
7 Feb 2020--29 Sep 2023\newline (500) &
1 Oct--30 Dec 2023\newline (22) &
1 Jan--30 Sep 2024\newline (16) &
538 / 3,766 \\

MEPS analysis &
6 h & 2 &
7 Feb 2020--29 Sep 2023\newline (500) &
1 Oct--30 Dec 2023\newline (22) &
1 Jan--30 Sep 2024\newline (16) &
538 / 1,076 \\

AROME Arctic &
6 h & 2 &
3 Feb 2022--29 Sep 2023\newline (1,000) &
1 Oct--30 Dec 2023\newline (21) &
1 Jan--30 Sep 2024\newline (16) &
1,037 / 2,074 \\

CERRA &
6 h & 2 &
1 Jan 2019--29 Sep 2023\newline (1,000) &
1 Oct--30 Dec 2023\newline (21) &
1 Jan--12 Sep 2024\newline (16) &
1,037 / 2,074 \\

TITAN &
1 h & 7 &
3 Jan 2020--29 Sep 2023\newline (1,000) &
1 Oct--30 Dec 2023\newline (21) &
1--30 Sep 2024\newline (16) &
1,037 / 7,259 \\

UWC-West &
3 h & 3 &
3 Oct 2020--30 Jun 2023\newline (1,000) &
1 Jul--14 Aug 2023\newline (21) &
16 Aug--28 Sep 2023\newline (16) &
1,037 / 3,111 \\
\bottomrule
\end{tabularx}
\caption{Data periods and sample sizes for each regional product. Numbers in
parentheses give the cases selected from each date range. The final column
reports the total number of cases and the corresponding number of regional
states across training, validation and test.}
\label{tab:data-splits}
\end{table}
The training split contains 5,000 cases, corresponding to 18,500 regional states, from which
we estimate the normalization statistics and PCA basis, construct the analog
archives and train the transport and decoder. The 128 validation cases contain
492 states and are used to select the architecture, checkpoint and retrieval
settings. The held-out test contains 96 cases and 368 states, with 16 cases
from each row of Table~\ref{tab:data-splits}. TITAN contains atmospheric variables
only, so precipitation verification uses the 80 test cases from the other regional datasets.
All time steps belonging to a case remain in the same split, and the three
splits are disjoint within each regional dataset. 

\subsection{Spatial compression and latent space}
\label{sec:latent}
The PCA described above reduces the atmospheric channel dimension from the
160-field union to 71 factors. For each regional product, applying the shared
basis $B$ to the normalized residuals produces 71 factor-score fields on its native
grid. We then reduce the spatial dimension by projecting these fields onto a
100,000-node triangular mesh covering the same regional domain.

Each regional product has its own mesh because the grids differ in extent,
resolution and geometry. We begin from a coarse triangular mesh of the domain
and refine it by repeatedly inserting the centroids of the largest interior
Delaunay triangles. This produces a nearly uniform spatial support and
retains the shape and connectivity of the regional domain. 

Let $\bar r_p$ denote the normalized atmospheric residual fields for regional
dataset $p$. The atmospheric target used
to train the transport model is
\begin{equation}
F_{1,p}=E_p(\bar r_p B)
       \in\mathbb R^{100000\times71},
\label{eq:encoding}
\end{equation}
where $E_p$ is the native-grid-to-mesh barycentric projection for dataset $p$. The resulting representation is small enough for one transport
model to operate across all regional products. 

\begin{figure}[t]
\centering
\includegraphics[width=\linewidth]{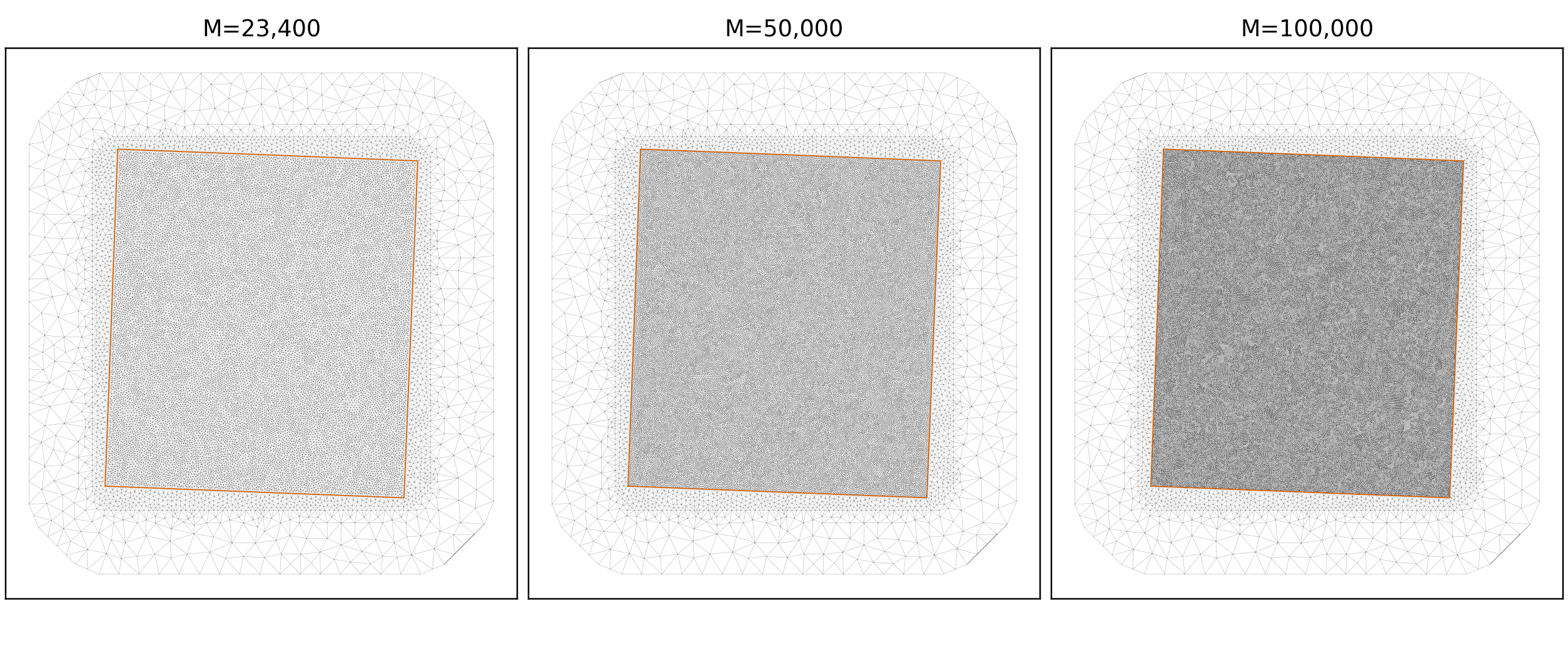}
\caption{Construction of the spatial latent mesh over a representative
regional domain. The mesh is refined by inserting points into the largest
interior triangles until it contains 100,000 nodes. The same construction is
applied separately to the geometry of each regional product.}
\label{fig:mesh}
\end{figure}

\subsection{Precipitation and specific humidity}
\label{sec:special-variables}
Precipitation is transported separately from the atmospheric factors. Its
combination of many dry grid points and a long upper tail made the atmospheric
PCA sensitive to a small number of intense events, so precipitation is kept as
a single spatial field on the same 100,000-node mesh. Precipitation is transformed as follows:
\begin{equation}
\mathrm{tp}'=
\log\left(1+\frac{\max\{\mathrm{tp},0\}}{0.1\ \mathrm{mm}}\right).
\label{eq:raintransform}
\end{equation}
Negative values are first set to zero, and the logarithm reduces the influence
of the largest accumulations while retaining resolution around the
$0.1$-mm wet threshold.
To obtain precipitation residuals, we subtract the
transformed global accumulation from the transformed regional accumulation over
the same time interval, then project this residual onto the 100,000-node mesh used for atmospheric variables. We train a separate transport model for the precipitation residual. At inference time, the transported residual is projected directly onto the
native grid using a fixed mesh-to-grid interpolation, added to the transformed
global background and converted back to millimetres.

Specific humidity is included in the atmospheric PCA and transported with the other atmospheric fields. The atmospheric reconstruction from inverse PCA first
produces an unconstrained estimate of the specific humidity $\widetilde q_p$ for each pressure level. We
express reconstructed humidity in the saturation-relative
coordinate
\begin{equation}
h_{d,p}(q,T)
=\operatorname{logit}\left[
\operatorname{clip}\left(
\frac{q}{c_{d,p}q_{\rm sat}(T,p)},
10^{-5},1-10^{-5}
\right)\right],
\label{eq:humidity-transform}
\end{equation}
where $q_{\rm sat}(T,p)$ is calculated using the mixed-phase Buck formulation
\citep{buck1981}. The dataset- and pressure-dependent coefficient is fitted
from the training data as
\begin{equation}
c_{d,p}
=\max\left\{
1.05,\;
1.02\max_{\mathrm{train},d}
\frac{q_p}{q_{\rm sat}(T_p,p)}
\right\}.
\label{eq:humidity-cap}
\end{equation}
The minimum value allows modest supersaturation, while the factor 1.02 leaves
a small margin above the largest training value. For example, the fitted MEPS
coefficients at 300, 500, 850 and 1000~hPa are 2.70, 2.41, 1.68 and 1.19;
the corresponding UWC-West values are 2.39, 2.71, 1.83 and 1.17.

Using the generated temperature $\widehat T_p$, the unconstrained decoder
output $\widetilde q_p$ gives the baseline coordinate
$\widetilde h_{d,p}=h_{d,p}(\widetilde q_p,\widehat T_p)$. Then, a small
humidity head predicts a correction $\Delta h_{d,p}$, giving
\begin{equation}
\widehat h_{d,p}=\widetilde h_{d,p}+\Delta h_{d,p},
\qquad
\widehat q_p=
c_{d,p}q_{\rm sat}(\widehat T_p,p)
\operatorname{sigmoid}(\widehat h_{d,p}).
\label{eq:humidity-inverse}
\end{equation}
The resulting $\widehat q_p$ replaces the unconstrained humidity
reconstruction. Specific humidity therefore remains part of the shared PCA
and transport, while its final value is adjusted according to the generated
temperature at the same pressure level for physical realism.

The atmospheric and
precipitation transports must use analogs from the same historical case to preserve
their pairing within each ensemble member.

\section{Latent analog transport and reconstruction}
\label{sec:methods}

\subsection{Analog retrieval}
\label{sec:retrieval}
Each regional archive links a historical global state $x$ with the atmospheric
residual observed at the same valid time and, when available, its precipitation
residual. We summarize the large-scale weather in each global state using 32
components derived from temperature, wind, pressure, geopotential and moisture
fields. These components are then centred and rescaled
to have equal variance. We denote by $e(x)$ the transformation of a global atmospheric state into
these 32 normalized components. We then compute the ordinary Euclidean
distance between the current and historical descriptors and retain the 64
nearest training cases from the same regional dataset and sampling frequency. The number of neighbours was selected after a small ablation study considering 12, 24, 32 and 64
historical cases. Forecast performance improved as the neighbourhood increased,
with relatively little difference between 32 and 64 neighbours. The descriptor $e(x)$ ranks the archived cases by their similarity to the
current weather and defines the set of historical residuals from which
the transport model is initialized. A target-free ranker selects 20 distinct
sources: the highest-scoring candidate is selected first, the nearest case
under $e(x)$ is retained if distinct, and the remaining sources follow the
learned ranking without duplication. Appendix~\ref{sec:member-ranking}
describes the ranker and its training.
\begin{figure}[t]
\centering
\includegraphics[width=0.78\linewidth]{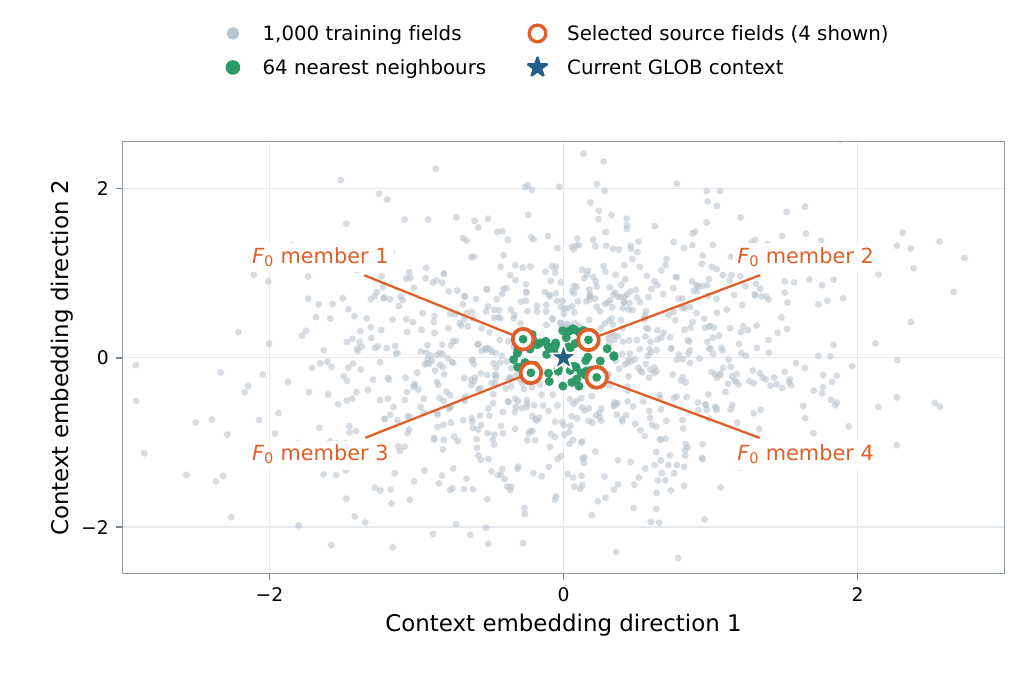}
\caption{Illustration of analog selection in the normalized descriptor space.
The positions are schematic and do not represent an actual case or sampled
distribution.
The four highlighted analogs illustrate the subsequent selection from the
nearest-neighbour candidate set.}
\label{fig:retrieval}
\end{figure}

\subsection{Multi-domain latent transport}
\label{sec:transport}
The atmosphere and precipitation use separate transport models, but both are
trained in the same way. For each training case, $F_0$ is the latent residual
from a retrieved historical analog and $F_1$ is the residual observed for the
current IFS state. We sample a position $t$ along the straight path between
them:
\begin{equation}
F_t=(1-t)F_0+tF_1,\qquad t\sim\mathcal U(0,1).
\label{eq:path}
\end{equation}
The model receives this intermediate state, its position $t$, a mesh
representation $c(x)$ of the current global weather and the regional static fields
$s_p$. We denote the velocity model by $u_\psi$, where $\psi$ contains its learned
parameters. Given the intermediate latent state $F_t$, time $t$, current global
context $c(x)$ and regional static fields $s_p$, the model predicts a velocity
field with the same dimensions as $F_t$. It is trained to approximate the
displacement from the historical residual $F_0$ to the target residual $F_1$:
\begin{equation}
\mathcal L_{\rm atm}(\psi)=
\mathbb E\left[
\frac{1}{NK}
\left\lVert
u_\psi(F_t,t,c(x),s_p)-(F_1-F_0)
\right\rVert_F^2
\right],
\label{eq:flowloss}
\end{equation}
where $N=100{,}000$ is the number of mesh nodes in the reduced spatial representation and $K=71$ is the number of
atmospheric factors after PCA reduction. At inference, integrating the predicted velocity adapts
the selected historical residual to the current weather.

The velocity model uses the graph encoder--processor--decoder architecture
common in recent data-driven weather models
\citep{lam2022graphcast,nipen2024regional,lang2024aifs,miralles2026ainca,nordhagen2025}. One set of weights is trained across all
regional products, and embeddings indicate which regional dataset the data come from and its
sampling frequency. Terrain and land-cover fields are projected onto each
dataset's 100,000-node mesh and supplied to both the atmospheric and
precipitation transport models.

The precipitation transport adds graph-gradient and directional spectral terms
to the flow-matching loss defined in Eq.~\ref{eq:flowloss}:
\begin{equation}
\mathcal L_{\rm tp}=
\mathcal L_{\rm vel}
+0.20\,\mathcal L_{\rm grad}
+1.0\,\mathcal L_{\rm spec},
\label{eq:rainloss}
\end{equation}
where $\mathcal L_{\rm vel}$ denotes Eq.~\ref{eq:flowloss} applied to the
one-channel precipitation transport. The graph-gradient term compares the
predicted and target velocity differences along the edges of the latent mesh.

For the spectral term, the predicted velocity and target displacement are
projected onto a fixed stride-eight subset of the native regional grid. Their
spatial means are removed before a two-dimensional real Fourier transform is
applied, and the loss compares their normalized log-power at each retained
wave vector. The comparison retains mostly information about spatial scale and
orientation. These additional terms help preserve precipitation boundaries and
directional structure during transport.

At inference time, the learned velocity is integrated from the selected analog at
$t=0$ to the generated residual at $t=1$:
\begin{equation}
\frac{\mathrm dF}{\mathrm dt}=u_\psi(F,t,c(x),s_p),
\qquad F(0)=F_0.
\label{eq:ode}
\end{equation}
We solve this equation using 20 equal Heun steps \citep{hairer1993solving}. Heun's method is a
second-order predictor--corrector scheme: each step first makes an Euler
prediction using the velocity at the current state, evaluates the velocity
again at the predicted state, and then updates the latent using the average of
the two velocities. The transport is deterministic once an analog has been
selected, so the 20 distinct historical residuals provide the ensemble
diversity.

\subsection{Native-grid reconstruction}
\label{sec:decoder}
The decoder reconstructs the transported atmospheric state on each native
regional grid. An Anemoi \texttt{GraphTransformerBackwardMapper}
\citep{anemoi2024} maps the 71 transported factors from the 100,000-node mesh
to the regional grid, with each native-grid point receiving information from
its three nearest mesh nodes. The latent factors and 15 static surface fields
are lifted to 256 channels, and the graph mapper uses eight attention heads
with the edges processed in four chunks.

The graph output is added to the fixed linear reconstruction obtained by
applying the inverse PCA transformation to the transported factors. A
convolutional module then works directly on the native grid to adjust spatial
structure that may be lost during projection from the coarser mesh. It contains
four depthwise residual blocks with dilation factors of 1, 2, 4 and 8, allowing
the reconstruction to use information over several spatial scales. The
pointwise humidity head described in
Section~\ref{sec:special-variables} uses the resulting native-grid features to
correct the saturation-relative coordinates of the available specific-humidity
levels.

The decoder is informed of the target regional grid through a dataset
embedding, together with embeddings for sampling frequency and lead time. Its
inputs also include the IDW4 global background, the field-availability mask and
the terrain and land-cover fields defined on that grid. Its weights are shared across
datasets, but the graph connections and interpolation operators follow each
regional grid. The mesh-to-grid atmospheric decoder has approximately 54 million
parameters.

Across training, the atmospheric reconstruction uses a field-balanced residual
mean-squared error, a native-grid gradient loss, multiscale errors evaluated
after downsampling by factors of 2, 4 and 8, and a
log-Fourier-spectrum loss. The humidity head additionally uses equally weighted
mean-squared errors in the saturation-relative coordinate and normalized
physical specific humidity. Precipitation bypasses the atmospheric decoder:
its separately transported one-channel residual is returned to the native grid
using the fixed interpolation described in
Section~\ref{sec:special-variables}. We also tested a dedicated precipitation decoder and a joint decoder receiving
both atmospheric and precipitation latents, but neither provided a clear
improvement over fixed interpolation for precipitation, for reasons that remain to be investigated.

\begin{figure}[t]
\centering
\includegraphics[width=\linewidth]{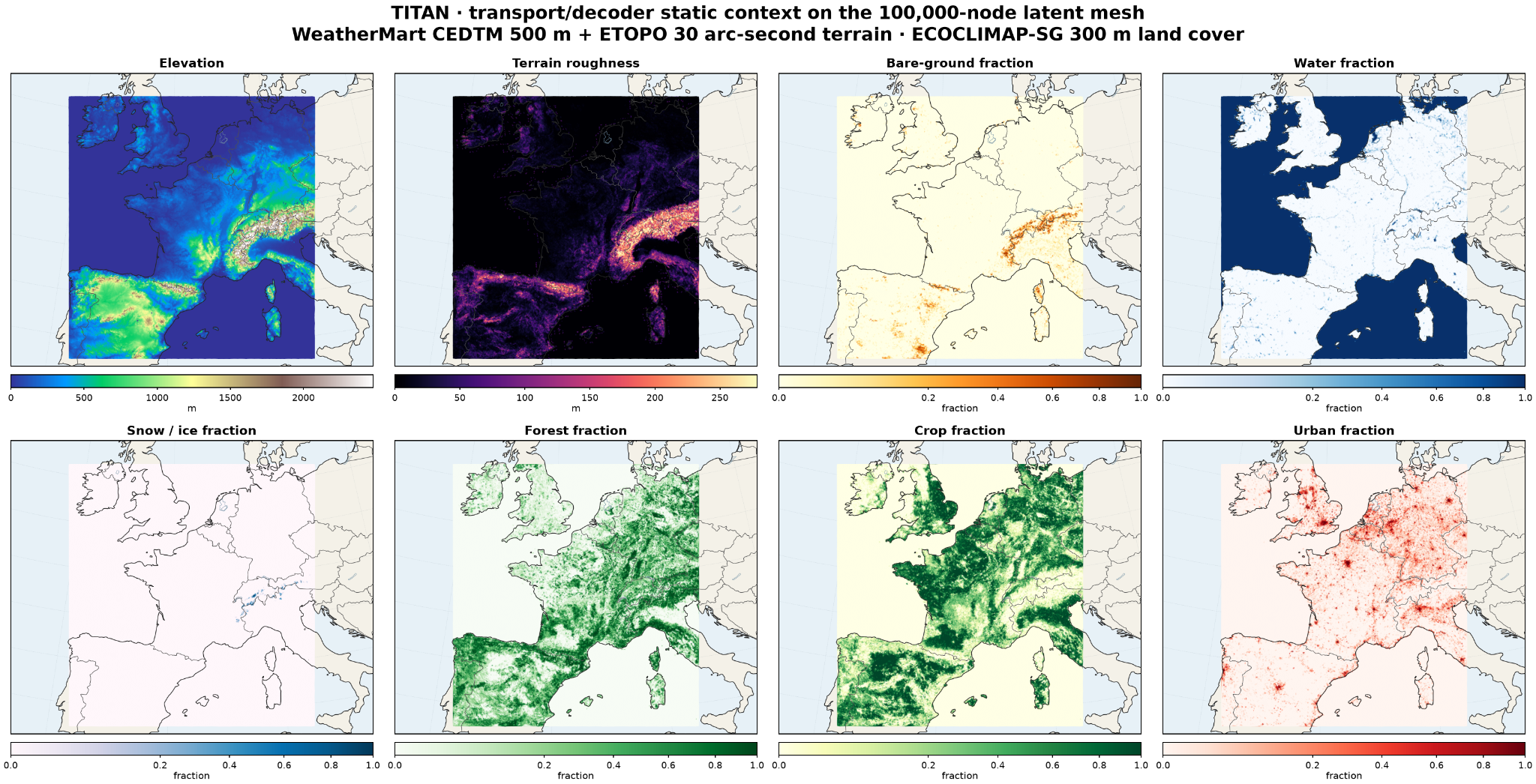}
\caption{High-resolution static context on one European regional grid.
Elevation and terrain roughness are derived from the 30-m Continental Europe
Digital Terrain Model, resampled to 500~m, together with the 30-arc-second
ETOPO 2022 product \citep{hengl2020cedtm,noaa2022etopo}. Land-cover fractions
come from ECOCLIMAP-SG at 300~m \citep{cnrm2026ecoclimap}. These fields are
projected onto the latent mesh for transport conditioning and supplied on the
native grid during reconstruction.}
\label{fig:static-context}
\end{figure}

\section{Verification}
\label{sec:verification}
\subsection{Main metrics and uncertainty quantification}
\label{sec:metrics}
The evaluation of the single-timestep downscaler includes five regional dataset and
sampling-frequency combinations: hourly and six-hourly MEPS, AROME Arctic,
CERRA and UWC-West. TITAN is not included in the reported endpoint scores.
Precipitation, 2-m temperature and surface pressure are evaluated over 80
cases, with 16 from each regional configuration. Dew point and both 10-m wind
components use 64 cases because these fields are unavailable from CERRA. The
dates were selected independently of observed precipitation, and precipitation
CRPS is averaged over all native-grid points, including dry points, before the
cases are given equal weight. Each case contains consecutive time steps as
defined in Section~\ref{sec:data-splits}.

We use the continuous
ranked probability score (CRPS) to evaluate the empirical distribution of the obtained ensemble
\citep{gneiting2007probabilistic}; because CRPS reduces to absolute error for a
deterministic forecast, IDW4 is compared using mean absolute error.
Ensemble-mean RMSE, spread--skill and memberwise error provide complementary
measures of point accuracy and dispersion.

For case $c$, let $x_{cmi}$ be member $m$ at valid native-grid point $i$,
$y_{ci}$ the verifying regional value, and
$\bar{x}_{ci}=M^{-1}\sum_{m=1}^{M}x_{cmi}$ the ensemble mean. The RMS
ensemble spread $S_c$ and ensemble-mean RMSE $E_c$ are defined by
\begin{equation}
S_c^2=\frac{1}{N_c}\sum_{i=1}^{N_c}
\left[\frac{1}{M}\sum_{m=1}^{M}
\left(x_{cmi}-\bar{x}_{ci}\right)^2\right],
\qquad
E_c^2=\frac{1}{N_c}\sum_{i=1}^{N_c}
\left(\bar{x}_{ci}-y_{ci}\right)^2,
\label{eq:spread-and-skill}
\end{equation}
where $N_c$ is the number of valid points. Thus, spread is the pointwise
ensemble standard deviation, calculated with divisor $M$, and summarized
over the domain by its root mean square. We calculate the pooled
spread--skill ratio as
\begin{equation}
\mathrm{SSR}=
\sqrt{\frac{M+1}{M-1}}
\left(\frac{\sum_c S_c^2}{\sum_c E_c^2}\right)^{1/2},
\label{eq:spread-skill-ratio}
\end{equation}
where $M=20$ is the number of members. The first factor accounts for the
finite ensemble size when the pointwise variance is calculated with divisor
$M$ \citep{leutbecher2008ensemble,fortin2014spread}. A ratio
of one is the reference for an exchangeable ensemble, while lower and higher
values indicate insufficient and excessive spread relative to the error of
the ensemble mean.

Structural similarity (SSIM) compares local intensity, contrast and structure
\citep{wang2004ssim}, and ``high-pass'' SSIM
focuses on finer-scale organization by subtracting a Gaussian-smoothed
background with a four-grid-cell scale. Log-spectral distance (LSD), adapted
here to two-dimensional radially averaged spectra from
\citet{gray1976distance}, compares windowed power spectra and is expressed as
an RMS difference in decibels. Higher values indicate better agreement for SSIM and high-pass SSIM, whereas
lower values are better for RMSE and LSD. CRPS, RMSE and spread--skill are
evaluated on every valid native-grid point. For the structural diagnostics,
we retain every $s$th row and column of the complete domain, where $s$ is the
smallest integer for which the longest grid axis is at most 512 cells. The
target and all members use the same cells. This reduces the diagnostic cost
without changing the generated fields. Appendix~\ref{app:member-ranking}
gives the individual-member assessment and candidate-ranking details.

We build paired confidence intervals from 10,000 bootstrap resamples. Concretely, for
each bootstrap replicate, we
\begin{enumerate*}[label=(\arabic*)]
    \item draw 16 cases with replacement from every regional configuration
    included in the score, giving 80 cases for precipitation, temperature and
    surface pressure and 64 cases for dew point and winds;
    \item retrieve the before-transport and after-transport values for every
    selected case; and
    \item calculate the paired change as described below.
\end{enumerate*}
For metrics defined as case averages, each replicate calculates the mean paired
change over the resampled cases. Spread--skill is a nonlinear ratio of pooled
ensemble spread to ensemble-mean error. Each replicate therefore recomputes the
complete finite-ensemble-corrected pooled ratio before and after transport from
the resampled cases, and then calculates the reduction in its absolute distance
from one. It is not calculated as a mean of casewise ratio changes.

The 95\% confidence interval is given by the 2.5th and 97.5th percentiles of
the 10,000 bootstrap changes. Favorable change is calculated as before minus
after for scores where lower is better and after minus before for scores where
higher is better. For spread--skill, favorable change is the absolute distance
from one before transport minus the corresponding distance after transport.
Ensemble scores use all 20 members; diagnostics calculated for target-free
member 0 are identified explicitly. Atmospheric maps usually show one member
and the ensemble mean.

\subsection{Precipitation diagnostics}
\label{sec:precip-metrics}
For precipitation, the probability of a wet event is the fraction of members
exceeding 0.1~mm at each grid point. We evaluate these probabilities with the
Brier score and a reliability diagram, and calculate the absolute difference
between the predicted and observed wet fractions in each case.

We evaluate precipitation structure with fractions skill score (FSS)
\citep{roberts2008scale} at 0.1, 1, 5 and 10~mm thresholds and 10, 25, 50, 100
and 200~km neighbourhoods. RMSE measures precipitation-amplitude error in
millimetres and is sensitive to displacement through the double penalty.
The SSIM and LSD diagnostics follow Section~\ref{sec:metrics}; precipitation
SSIM is evaluated after applying $\log(1+x)$.
We introduce Phase-F, Event-F and spectral-CV
similarity as custom diagnostics in this study, roughly inspired by the Fourier Correlation loss used in previous studies \citep{miralles2026ainca}. Let
$r=\log(1+y)$ and
$m=\log(1+\widehat y)$ denote the nonnegative target and one
member on the grid used for diagnostics. After subtracting the spatial mean
and applying a separable Hann window $w$, we write
\begin{equation}
R=\mathcal F_2\{w(r-\bar r)\},\qquad
M=\mathcal F_2\{w(m-\bar m)\}.
\label{eq:phase-fourier-fields}
\end{equation}
For the Fourier cells $\mathcal K$ corresponding to structures spanning
4--128 diagnostic-grid cells, Phase-F is
\begin{equation}
\mathrm{Phase\mbox{-}F}(r,m)=
\frac{\operatorname{Re}\sum_{k\in\mathcal K}\overline{R_k}M_k}
{\max\!\left[10^{-20},
\left\{
\left(\sum_{k\in\mathcal K}|R_k|^2\right)
\left(\sum_{k\in\mathcal K}|M_k|^2\right)
\right\}^{1/2}\right]}.
\label{eq:phase-f}
\end{equation}
The complex coefficients retain information about the position and
orientation of precipitation structures, and a comparison with no energy in
this frequency band receives a score of zero.

Event-F applies the same score to the parts of the domain where the target
contains most of its precipitation. We retain at most three overlapping
square windows with the largest target energy
$E_\ell=\sum_{j\in\ell}r_j^2$ and calculate
\begin{equation}
\mathrm{Event\mbox{-}F}(r,m)=
\frac{\sum_{\ell\in\mathcal W_3}E_\ell\,
\mathrm{Phase\mbox{-}F}(r_\ell,m_\ell)}
{\sum_{\ell\in\mathcal W_3}E_\ell}.
\label{eq:event-f}
\end{equation}
The window side is 30\% of the shorter grid dimension, bounded between 64 and
192 cells, and neighbouring windows overlap by half their width. For a dry
target, Event-F uses the whole domain.

For spectral-CV similarity, $P^f_{b,\theta}$ is the mean Fourier power of
field $f$ in wavelength band $b$ and directional sector $\theta$, and
\begin{equation}
C^f_b=\frac{\operatorname{sd}_{\theta}(P^f_{b,\theta})}
{\operatorname{mean}_{\theta}(P^f_{b,\theta})}.
\end{equation}
Using 30 wavelength bands from 5 to 200~km and 18 directional sectors of
10 degrees in one conjugate half-plane, we can write the similarity as
\begin{equation}
S_{\rm CV}(r,m)=\exp\!\left\{-
\left[\frac{1}{|\mathcal B|}\sum_{b\in\mathcal B}
\left(\log(1+C^m_b)-\log(1+C^r_b)\right)^2\right]^{1/2}\right\},
\label{eq:spectral-cv}
\end{equation}
where $\mathcal B$ contains the wavelength bands populated for both fields.
This score compares scale-dependent anisotropy and directional texture, but
does not typically retain the location or motion of a feature.
Higher values indicate better agreement for Phase-F, Event-F and CV.
These diagnostics use the same deterministic full-domain grid as the structural
metrics in Section~\ref{sec:metrics}. The Brier score, wet-frequency bias,
reliability diagram and rank histogram also use this diagnostic grid.

\section{Results}
\label{sec:results}

\subsection{Quantitative precipitation assessment}\label{sec:precip-results}
Table~\ref{tab:path} compares three stages of the evaluated single-time downscaling
task. The first
column uses the 20 historical regional analyses selected as analogs.
For the second, the historical precipitation residuals are projected onto the
regional grid and added to the current global IDW4 background in transformed
precipitation space. The third transports these residuals before applying the
same reconstruction. Across the test precipitation cases, using the current global
background reduces CRPS from 0.45 to 0.30, or by approximately one third.
Transport reduces it further to 0.25, about 19\% below the untransported
residual ensemble and 45\% below the raw
historical analogs. The same ordering holds for all five regional datasets,
and paired bootstrap confidence intervals exclude zero for both successive improvements.
\begin{table}[ht!]
\centering\tablefont
\begin{tabularx}{\linewidth}{@{}L{3cm}YYY@{}}
\toprule
Regional dataset & Historical field & Historical residuals on current global background & Transported \\
\midrule
MEPS hourly & 0.54 & 0.30 & \textbf{0.25} \\
MEPS 6-hourly & 0.52 & 0.35 & \textbf{0.28} \\
AROME Arctic & 0.22 & 0.16 & \textbf{0.13} \\
CERRA & 0.40 & 0.27 & \textbf{0.22} \\
UWC West & 0.56 & 0.44 & \textbf{0.36} \\
\midrule
All precipitation cases & 0.45 & 0.30 & \textbf{0.25} \\
\bottomrule
\end{tabularx}
\caption{Six-hour precipitation CRPS for three 20-member ensembles constructed
from the same retrieved analogs. The first column scores the historical
analogs vs target directly. The second projects their precipitation residuals
onto the current global IDW4 background, and the third applies transport before
the same reconstruction. The final row combines the test cases from the five
regional datasets with precipitation. Values are rounded to two decimal
places and lower is better.}
\label{tab:path}
\end{table}

Table~\ref{tab:precip-scores} compares the current-background and transported
ensembles over the same 80 cases. The clearest change occurs within individual
members: transport reduces mean member RMSE by approximately 45\%, while
ensemble-mean RMSE decreases by 24\% and CRPS by 19\%. Both forms of SSIM
increase by approximately 0.09, and LSD falls by one third. Transport therefore
improves precipitation amplitude, small-scale structure and the distribution
of power across spatial scales for the typical member, with part of this gain
remaining after averaging the ensemble. The changes in Phase-F, Event-F and CV
are small and their paired intervals include zero. Exact feature placement and
directional texture are consequently less certain than the improvements in
amplitude and structure. This is consistent with an ensemble in which several
regional positions remain plausible for a given global state, and it also
explains why selecting the most useful member without the regional target
remains difficult.

\begin{table}[t]
\centering
\fontsize{11}{11}\selectfont
\begin{tabularx}{\linewidth}{@{}L{5cm}L{4.5cm}L{2cm}Y@{}}
\toprule
Metric & Historical residuals on current global background & Transported & Favorable change [95\% CI] \\
\midrule
CRPS (mm) & 0.303 & \textbf{0.247} & \textbf{$+0.056$ [0.051, 0.061]} \\
Ensemble-mean RMSE (mm) & 1.398 & \textbf{1.060} & \textbf{$+0.338$ [0.273, 0.414]} \\
Mean member RMSE (mm) & 2.450 & \textbf{1.356} & \textbf{$+1.094$ [0.923, 1.287]} \\
SSIM & 0.459 & \textbf{0.544} & \textbf{$+0.085$ [0.080, 0.090]} \\
High-pass SSIM & 0.349 & \textbf{0.437} & \textbf{$+0.087$ [0.081, 0.094]} \\
Event-F & 0.678 & 0.685 & $+0.007$ [$-0.008$, 0.022] \\
Phase-F & 0.545 & 0.539 & $-0.006$ [$-0.016$, 0.005] \\
CV & 0.825 & 0.827 & $+0.002$ [$-0.001$, 0.005] \\
LSD (dB) & 6.646 & \textbf{4.485} & \textbf{$+2.161$ [1.694, 2.636]} \\
\bottomrule
\end{tabularx}
\caption{Precipitation scores before and after transport over the test set. The last column gives the reduction for error metrics and the
increase for similarity metrics, so positive values favour transport.
Brackets show 95\% confidence bounds. Bold values mark improvements whose
paired interval excludes zero.}
\label{tab:precip-scores}
\end{table}

\subsection{Global-to-regional downscaling skill over multiple domains in Europe}
\label{sec:regional-results}
\begin{figure}[ht!]
\centering
\includegraphics[width=0.98\linewidth]{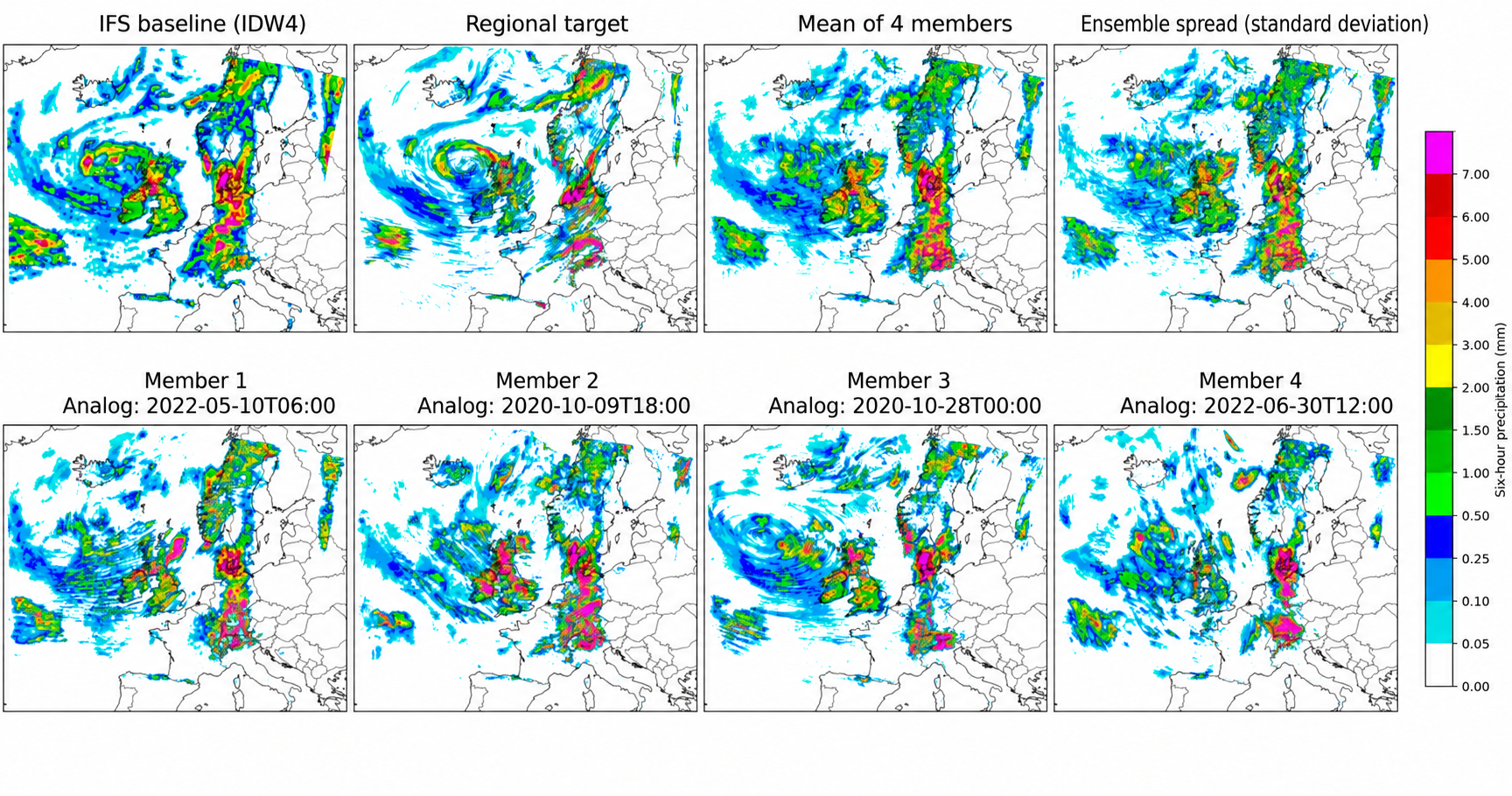}
\caption{UWC West validation example at 1800 UTC 12 August 2023. The first row shows the IDW4 IFS baseline, regional target, mean of the four displayed members and ensemble spread for six-hour
precipitation. The lower row shows these four transported members.}
\label{fig:uwc-members}
\end{figure}

Figure~\ref{fig:uwc-members} shows a UWC West validation event containing a
cyclone west of Denmark and a narrow convective band extending northward from
central Europe. The transported members retain the cyclone-scale circulation
and connected precipitation structures while varying the position and
intensity of the rain shield. Member 3 gives the closest visual representation
of the curved shield and narrow convective band. The ensemble preserves the
synoptic event supplied by the global background and represents several
regional scenarios of its smaller-scale structure, as expected from a
probabilistic downscaler. Appendix~\ref{app:member-ranking} gives the full
member comparison and examines how target-based diagnostics and target-free
candidate ranking relate to the quality of individual members.

\begin{figure}[ht!]
\centering
\begin{subfigure}[t]{.49\linewidth}
    \centering
    \includegraphics[width=\linewidth,trim=0 0 0 130,clip]{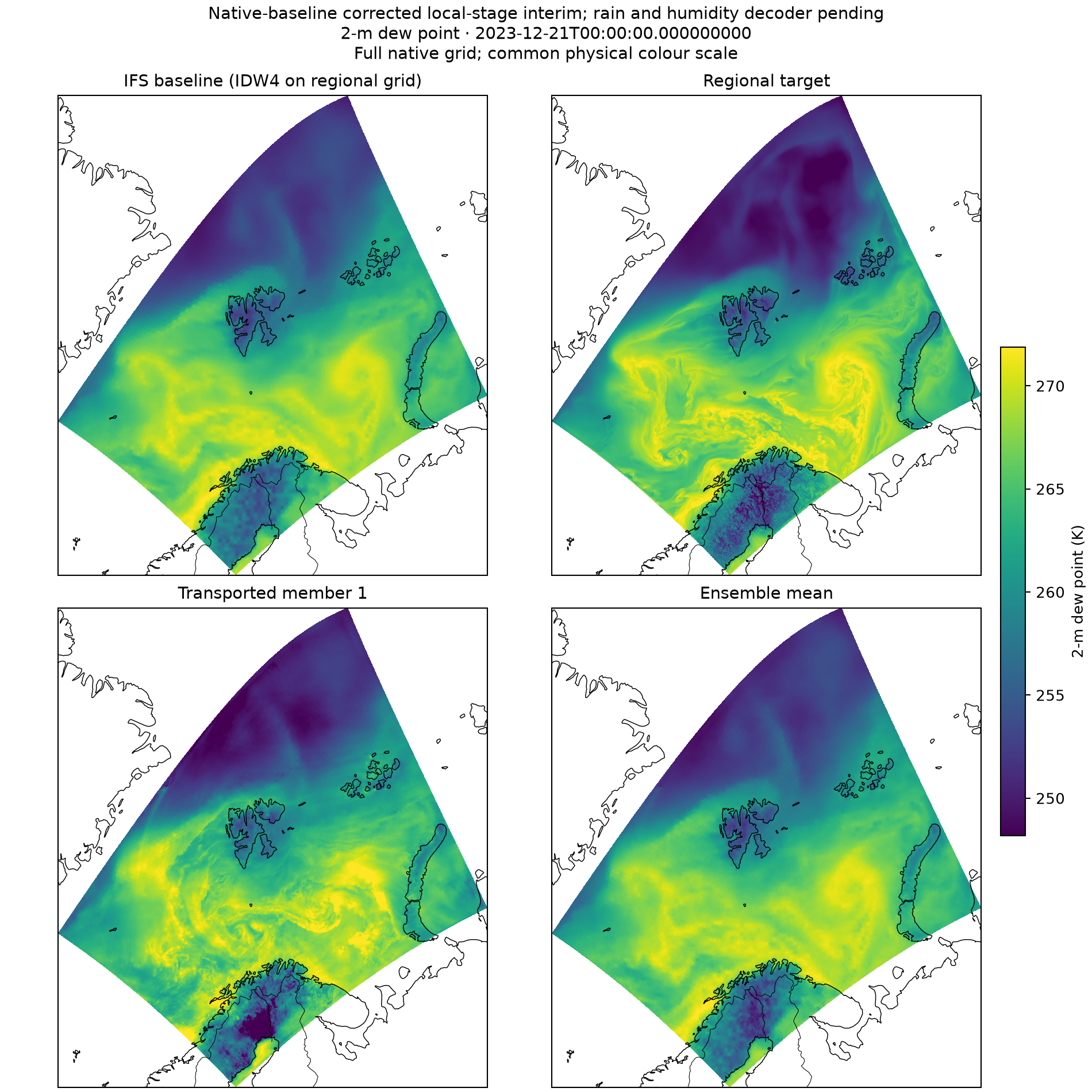}
    \caption{AROME Arctic 2-m dew point at 0000 UTC 21 December 2023.}
    \label{fig:arome-dewpoint}
\end{subfigure}
\hfill
\begin{subfigure}[t]{.49\linewidth}
    \centering
    \includegraphics[width=\linewidth,trim=0 0 0 130,clip]{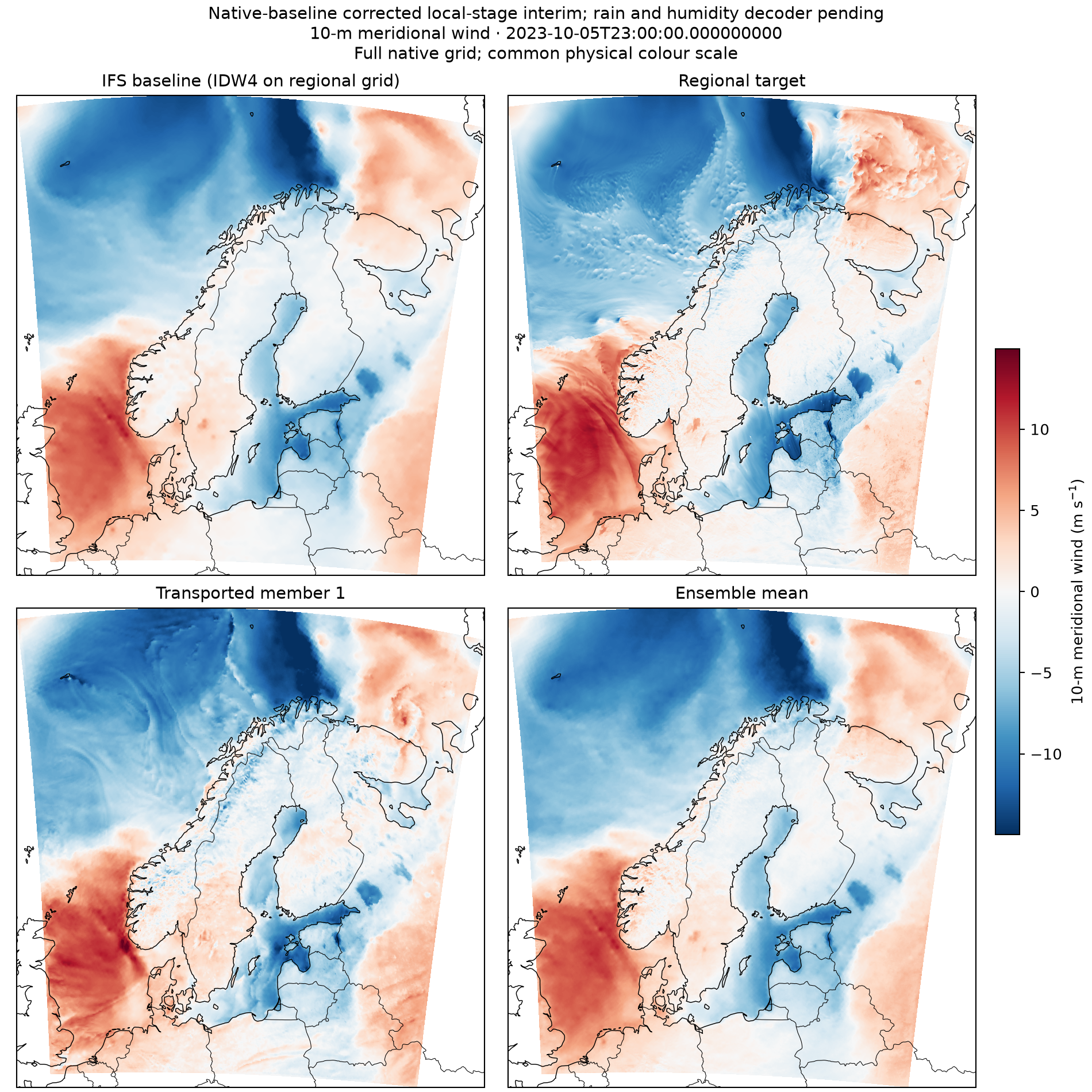}
    \caption{MEPS 10-m meridional wind at 2300 UTC 5 October 2023.}
    \label{fig:meps-wind}
\end{subfigure}
\caption{Validation examples on two regional grids. Each subfigure shows the
IDW4 global background, regional target, one transported member and ensemble
mean on the same physical scale.}
\label{fig:regional-examples}
\end{figure}

The same transport and atmospheric decoder weights are used across the
European regional grids, with each dataset retaining its own mesh, projection
operators and high-resolution static context. In a validation case from AROME
Arctic, the complete analog-initialized system reconstructs filamentary
dew-point structure over the Nordic Seas and sharper gradients around Svalbard
(Figure~\ref{fig:arome-dewpoint}). Over the MEPS grid, the complete system
produces frontal, coastal and terrain-related variability in 10-m meridional
wind while preserving the large-scale flow
(Figure~\ref{fig:meps-wind}). The reconstructed features follow coastlines,
terrain and weather-system boundaries.

Transport improves 2-m temperature, dew point and both 10-m wind components
(Table~\ref{tab:surface}). For these four variables, ensemble CRPS,
ensemble-mean RMSE and mean-member RMSE decrease, with paired confidence
intervals excluding zero. Surface-pressure errors increase slightly in all
three scores. The structural diagnostics for target-free member 0 show a
smaller change: SSIM is nearly unchanged, high-pass SSIM decreases slightly,
and LSD improves clearly for both wind components. The temperature, dew-point
and pressure LSD changes remain uncertain. These scores are consistent with
the retrieved analog providing much of the fine-scale structure, while
transport improves amplitude and overall placement without a clear increase
in atmospheric high-frequency texture.

\begin{table}[t]
\centering
\fontsize{10}{9.6}\selectfont
\setlength{\tabcolsep}{4pt}
\begin{tabularx}{\linewidth}{@{}L{4cm}YYY@{}}
\toprule
Surface field & Ensemble CRPS change [95\% CI] & Ensemble-mean RMSE change [95\% CI] & Mean-member RMSE change [95\% CI] \\
\midrule
2-m temperature & \textbf{$\uparrow$ 0.0140 [0.0097, 0.0183]} & \textbf{$\uparrow$ 0.0233 [0.0157, 0.0310]} & \textbf{$\uparrow$ 0.0381 [0.0236, 0.0528]} \\
2-m dew point & \textbf{$\uparrow$ 0.0098 [0.0042, 0.0159]} & \textbf{$\uparrow$ 0.0168 [0.0062, 0.0276]} & \textbf{$\uparrow$ 0.0853 [0.0563, 0.1150]} \\
10-m zonal wind & \textbf{$\uparrow$ 0.0145 [0.0114, 0.0175]} & \textbf{$\uparrow$ 0.0213 [0.0167, 0.0259]} & \textbf{$\uparrow$ 0.0251 [0.0074, 0.0421]} \\
10-m meridional wind & \textbf{$\uparrow$ 0.0139 [0.0102, 0.0177]} & \textbf{$\uparrow$ 0.0196 [0.0143, 0.0249]} & \textbf{$\uparrow$ 0.0167 [0.0002, 0.0332]} \\
Surface pressure & $\downarrow$ $-0.0068$ [$-0.0103$, $-0.0031$] & $\downarrow$ $-0.0052$ [$-0.0075$, $-0.0029$] & $\downarrow$ $-0.0237$ [$-0.0277$, $-0.0199$] \\
\bottomrule
\end{tabularx}

\vspace{0.8em}
\begin{tabularx}{\linewidth}{@{}L{2.5cm}YYY@{}}
\multicolumn{4}{@{}l}{\textit{Target-free member-0 structural scores}} \\
\toprule
Surface field &
SSIM change [95\% CI] &
High-pass SSIM change [95\% CI] &
LSD change [95\% CI] \\
\midrule
2-m temperature &
$\downarrow$ $-0.0008$ [$-0.0029$, 0.0014] &
$\downarrow$ $-0.0117$ [$-0.0145$, $-0.0089$] &
$\uparrow$ 0.0454 [$-0.0229$, 0.1205] \\

2-m dew point &
$\downarrow$ $-0.0003$ [$-0.0066$, 0.0063] &
$\downarrow$ $-0.0086$ [$-0.0122$, $-0.0051$] &
$\uparrow$ 0.1582 [$-0.0149$, 0.3556] \\

10-m zonal wind &
$\uparrow$ 0.0022 [$-0.0013$, 0.0058] &
$\downarrow$ $-0.0023$ [$-0.0036$, $-0.0011$] &
\textbf{$\uparrow$ 0.1998 [0.0743, 0.3314]} \\

10-m meridional wind &
$\uparrow$ 0.0003 [$-0.0032$, 0.0039] &
$\downarrow$ $-0.0023$ [$-0.0035$, $-0.0011$] &
\textbf{$\uparrow$ 0.2450 [0.1074, 0.3912]} \\

Surface pressure &
$\downarrow$ $-0.0008$ [$-0.0010$, $-0.0007$] &
$\downarrow$ $-0.0126$ [$-0.0140$, $-0.0112$] &
$\uparrow$ 0.0052 [$-0.0148$, 0.0259] \\
\bottomrule
\end{tabularx}
\caption{Change in surface-variable scores after atmospheric transport.
Favorable change is defined as a reduction in error or an increase in
similarity. Arrows show the direction of the mean change, and bold values mark
improvements whose paired 95\% confidence interval excludes zero.}
\label{tab:surface}
\end{table}

\subsection{Ensemble dispersion and precipitation occurrence}

The spread--skill ratios for dew point and both wind components remain close
to one before and after transport, while temperature is mildly under-dispersive
(Table~\ref{tab:ensemble-calibration}). Surface pressure remains strongly
under-dispersive despite a small movement towards one. Precipitation changes
more substantially: the current-background analog ensemble has excessive
spread, and transport moves it much closer to the reference value while
leaving some under-dispersion.

\begin{table}[t]
\centering
\fontsize{11}{11}\selectfont
\begin{tabularx}{\linewidth}{@{}L{4.2cm}L{4.8cm}L{2cm}Y@{}}
\toprule
Diagnostic & Historical residuals on current global background & Transported &
Favorable change [95\% CI] \\
\midrule
\multicolumn{4}{@{}l}{\textit{Finite-ensemble-corrected pooled spread--skill
ratio (reference value: 1)}} \\
2-m temperature
& 0.931 & 0.928 & $-0.003$ [$-0.024$, 0.019] \\
2-m dew point
& 1.035 & 0.979 & $+0.014$ [$-0.042$, 0.083] \\
10-m zonal wind
& 0.990 & 0.998 & $+0.008$ [$-0.016$, 0.022] \\
10-m meridional wind
& 0.980 & 0.994 & $+0.014$ [$-0.017$, 0.030] \\
Surface pressure
& 0.365 & 0.384 & \textbf{$+0.019$ [0.015, 0.023]} \\
Six-hour precipitation
& 2.029 & 0.818 & \textbf{$+0.847$ [0.639, 1.025]} \\
\bottomrule
\end{tabularx}
\caption{Finite-ensemble-corrected spread--skill ratios before and
after transport. For
spread--skill, the final column measures movement towards one. Positive values favour transport, and bold values mark changes whose
paired 95\% confidence interval excludes zero.}
\label{tab:ensemble-calibration}
\end{table}

\begin{figure}[t]
\centering
\includegraphics[width=.5\linewidth]
{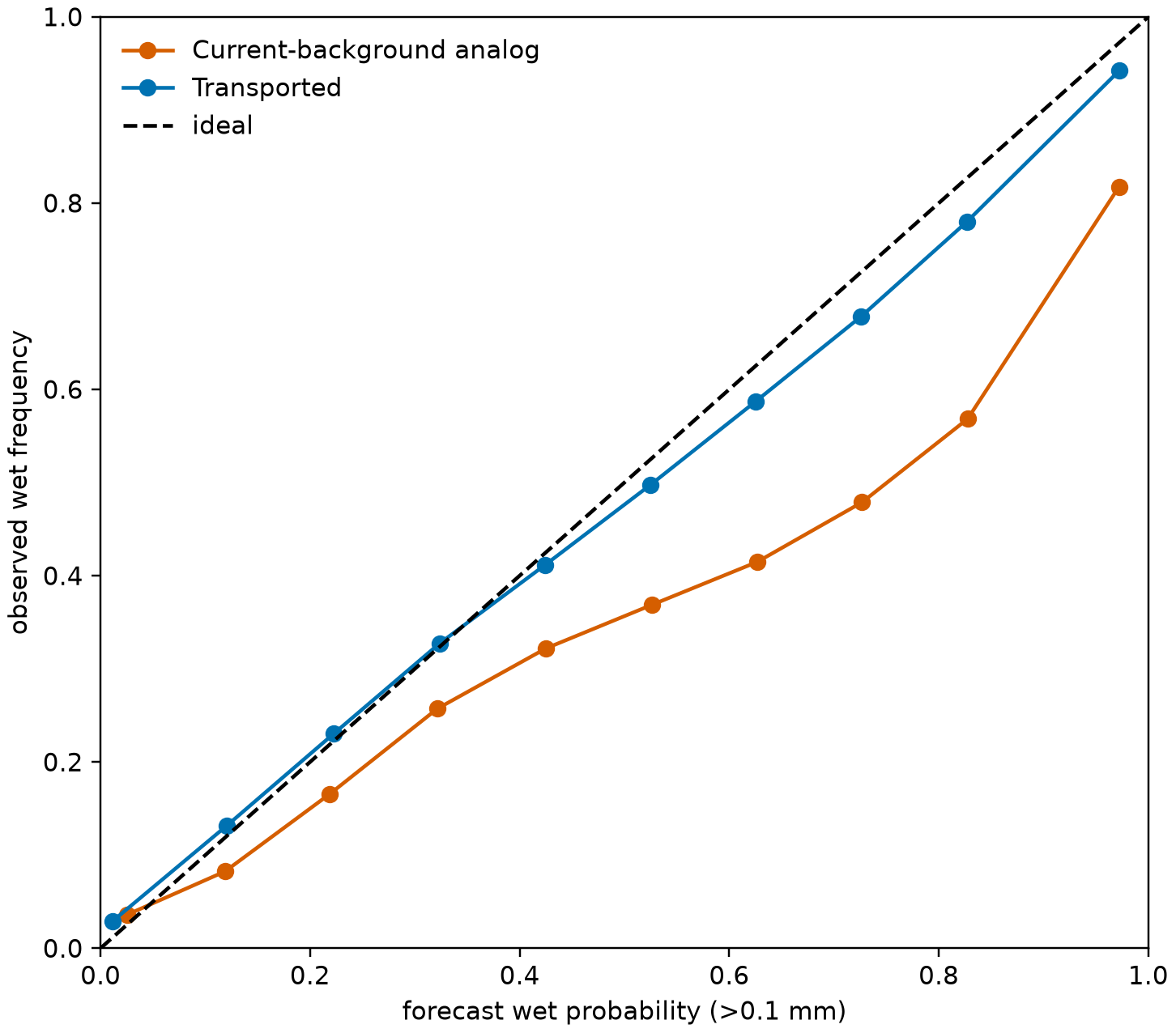}
\caption{Reliability of the 20-member probability of six-hour precipitation
above 0.1~mm over the test set. Probabilities are grouped within each regional
dataset before the datasets are given equal weight. The dashed diagonal shows
perfect reliability.}
\label{fig:precip-reliability}
\end{figure}

Transport also improves the probability of precipitation above 0.1~mm in
every regional dataset. The Brier score and the mean absolute wet-frequency
bias both decrease, while the transported wet fraction is 0.326 compared to
0.325 in the regional targets. The reliability curve therefore lies much
closer to the observed target after transport (Figure~\ref{fig:precip-reliability}). 

\section{Controlled single-domain benchmark}
\label{sec:toy-comparison}

We evaluate source initialization and compare generative models in a single-domain (MEPS)
experiment, separately from the multi-domain evaluation above. The controlled
source ablation uses separately trained flow-matching models with the same
architecture and training budget, initialized from matched historical
residuals, randomly selected historical residuals or Gaussian noise. We then
compare matched analog transport with a CorrDiff-like model with equivalent size trained on the same data (referred to as CorrDiff-mini throughout the rest of the Section) and a full-grid EDM on the common global-to-regional task. These
diffusion baselines generate regional detail by progressively denoising
Gaussian noise instead of transporting a retrieved residual. The complete experimental setup and evaluation protocol are described
in detail in \citet{miralles2026analogtransport}. That study also evaluates
\atmomorph{} against a released CorrDiff checkpoint trained on central
European data \citep{nvidia2026cosmo}. 

\begin{figure}[t]
\centering
\includegraphics[width=\linewidth]{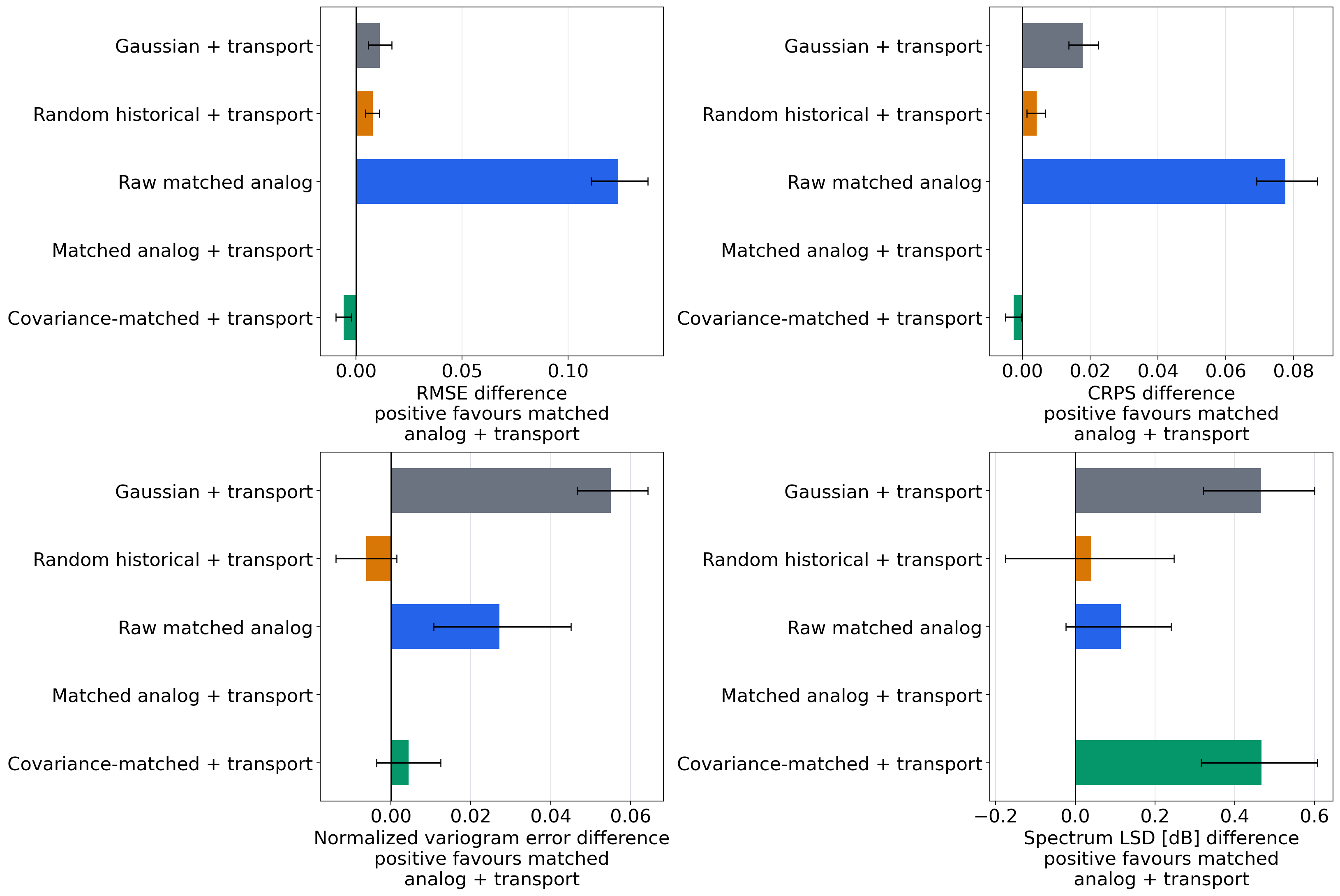}
\caption{Controlled single-domain source-distribution experiment. Bars show
the difference between each control and matched analog transport; positive
values favour matched analog initialization. Each learned source
configuration uses a separately trained transport with the same architecture
and training budget.}
\label{fig:source-ablation}
\end{figure}

Matched analog transport gives lower RMSE, CRPS, variogram error and spectral
error than Gaussian-initialized transport
(Figure~\ref{fig:source-ablation}). It also improves the point scores over random
historical sources, while transport improves on decoding the matched analogs
directly. Under this training protocol, the gain therefore depends on both the
retrieved initialization and its subsequent transport.

\begin{figure}[t]
\centering
\includegraphics[width=\linewidth]{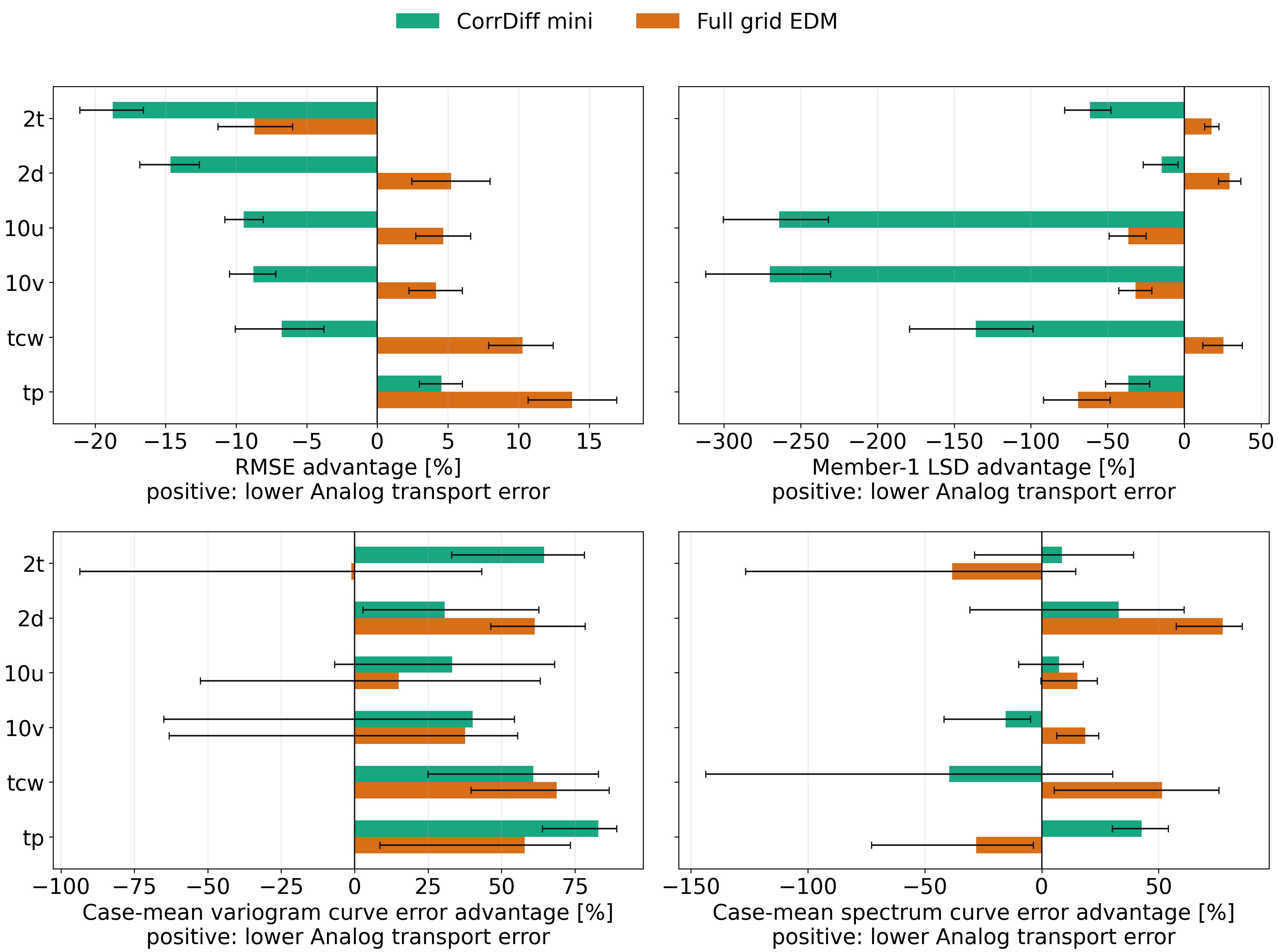}
\caption{Single-domain comparison of analog transport with CorrDiff-mini and
a full-grid EDM. Positive values indicate lower error for analog transport.
Whiskers show paired 95\% case-bootstrap intervals.}
\label{fig:benchmark}
\end{figure}

CorrDiff-mini has lower atmospheric RMSE and memberwise spectral error, while
analog transport has lower precipitation RMSE and often reproduces the target
variogram more closely (Figure~\ref{fig:benchmark}). The comparison
shows metric-dependent strengths and a quality--cost trade-off. Unlike the native-grid diffusion baselines, the
analog system performs its repeated generative updates in a compressed latent
representation before native-grid reconstruction. All benchmark models are
trained for this single regional domain.

\section{Model and training cost}
\subsection{Training time}
Table~\ref{tab:compute} reports the complete measured allocation for the
selected multi-domain model. Atmospheric and precipitation transport requires
324 and 220 GPU-hours on NVIDIA A100 GPUs, while native-grid decoding accounts for most of the
training cost: 1,969 GPU-hours for the base stage and 1,325 GPU-hours for
local refinement. Humidity specialization and analog ranking add 2.0
GPU-hours. The complete chain therefore uses $\approx 3{,}840$ GPU-hours over 29~h
56~min of accumulated wall time. Several components can be trained
concurrently.

\begin{table}[ht]
\centering\tablefont
\begin{tabularx}{\linewidth}{@{}L{4.0cm}L{4.3cm}L{4.3cm}Y@{}}
\toprule
Component & Allocation & Wall time & GPU-hours \\
\midrule
Atmospheric transport & 32 GPUs & 10 h 07 min & 324 \\
Precipitation transport & 32 GPUs & 6 h 53 min & 220 \\
Decoder: base stage & 260 GPUs & 7 h 34 min & 1,969 \\
Decoder: local refinement & 256 GPUs & 5 h 11 min & 1,325 \\
Humidity heads & 64 GPUs & 2 min & 1.8 \\
Target-free analog ranker & 1 GPU & 9 min & 0.2 \\
Bank, PCA and indexes & CPU only & --- & 0 \\
\midrule
Complete multi-domain model & & 29 h 56 min & $\approx 3{,}840$ \\
\bottomrule
\end{tabularx}
\caption{Measured training cost of the selected one-to-one multi-domain
global-to-regional downscaler. Wall times are accumulated across stages, while GPU-hours account for
their different allocations. Bank construction, PCA and indexing run on CPUs.}
\label{tab:compute}
\end{table}

These figures include both transports, both decoder stages, the humidity heads
and the analog ranker, with training data drawn from all regional datasets used
by \atmomorph{}. The published four-field Taiwan CorrDiff experiment, trained
for one regional domain, used 21,504 GPU-hours
\citep{mardani2025corrdiff}. The complete multi-domain \atmomorph{} chain uses
about 18\% of that reported allocation while producing a multilevel
atmospheric and precipitation ensemble across several regional
configurations. Note that this is a raw GPU-hour comparison across different hardware,
tasks and output sets.

\subsection{Training cost of the temporal experiments}
The history-conditioned and sequence models in Appendix~\ref{app:temporal} have their own
atmospheric and precipitation transports. Table~\ref{tab:temporal-compute}
reports the GPU-hours used to train them. These additional runs are separate
from the $\approx 3{,}840$ GPU-hours reported for the selected one-to-one multi-domain
model.

\begin{table}[ht]
\centering\tablefont
\begin{tabularx}{\linewidth}{@{}Yrrr@{}}
\toprule
Experiment & Atmospheric transport & Precipitation transport & Total \\
\midrule
2 past states $\rightarrow$ 1 endpoint & 652.6 & 528.8 & 1,181.4 \\
3 past states $\rightarrow$ 1 endpoint & 904.8 & 757.6 & 1,662.4 \\
3 past states $\rightarrow$ 3 future states & 1,578.2 & 942.5 & 2,520.6 \\
\midrule
All temporal experiments & 3,135.5 & 2,228.9 & 5,364.5 \\
\bottomrule
\end{tabularx}
\caption{Training cost of the temporal transport experiments in GPU-hours.
The models reuse the multi-domain latent representation and native-grid
decoder.}
\label{tab:temporal-compute}
\end{table}

\subsection{Inference time}
A 20-member ensemble takes between 2~min 45~s and 5~min on one NVIDIA
A100 GPU, depending on the size of the regional grid. Assigning one GPU to each
regional configuration allows all six to run concurrently in 4~min 52~s.
Repeated flow updates take place on the 100,000-node latent, followed by one
native-grid reconstruction per member. This makes a broad 20-member product
practical on operational hardware and leaves the same latent available for
endpoint downscaling, regional trajectories and forecast conditioning without
changing the native output grids.

\section{Conclusion}
We introduce \atmomorph, an analog-initialized latent transport system that
downscales the operational N320 IFS across regional products with different grids
and sampling frequencies. Complete historical residuals initialize 20
members, atmospheric corrections are transported through a shared
spatial factor latent, and a separate precipitation flow retains the
properties of accumulated rainfall. Native-grid reconstruction combines the
transported state with detailed terrain and land cover.

The single-domain source ablation shows that the matched analog
initialization adds skill beyond the tested Gaussian and random historical
sources, and the comparison with diffusion shows strongly metric-dependent
results. In the multi-domain experiment, retrieval provides a complete regional
residual with organized spatial and cross-variable structure. Reconstructing
that residual around the current global background gives the largest
precipitation improvement, and latent transport provides a further
case-dependent correction. Transport also improves precipitation-occurrence probabilities in every
evaluated regional configuration and brings the ensemble spread closer to the
error of its mean. This is important for an operational system driven by
routinely available global forecasts.

We complement quantitative scores with some case studies. Over Western Europe, individual
members can produce a curved cyclone rain shield, a narrow convective band and wind
fields that remain consistent with those precipitation structures. Similar examples in the Arctic region recover moisture filaments, coastal gradients and
terrain-organized winds on very different grids. These fields are generated
with one set of transport and reconstruction weights, while each product keeps
its own geometry and high-resolution static context. The result is a regional
ensemble whose members look like complete weather states, including features
that are usually smoothed out in the ensemble mean.

Training the complete multi-domain system uses $\approx 3{,}840$ GPU-hours over
approximately 30 accumulated hours of wall time. A 20-member regional
ensemble takes less than five minutes on one GPU, and several domains can be
processed concurrently. The same latent representation
also supports single-timestep downscaling and short regional sequences without
redesigning the output grid, making it a useful interface for forecast
conditioning and probabilistic fine-tuning.

Several limitations remain. Surface-pressure amplitude scores
degrade slightly, and its ensemble remains strongly under-dispersive. The
transported precipitation ensemble is also under-dispersive, and its rank
histogram remains non-uniform, making an explicit calibration stage a natural
next step. The target-free atmospheric member shows little change in SSIM
together with a small reduction in high-pass SSIM. Adding input
history does not improve the matched endpoint in the tested configurations,
and the three-output example has not yet been evaluated with lead-dependent
scores (Appendix~\ref{app:temporal}). The finite archive also
bounds the weather regimes to available historical data.

A further extension would be to downscale global ensemble forecasts from IFS
ENS or AIFS. Applying \atmomorph{} to each global member would allow regional
scenarios to reflect uncertainty in the large-scale forecast, as well as the
regional variability supplied by the historical analogs. This would also require
evaluating how these two sources of variability can be combined and whether the
resulting ensembles remain calibrated across forecast lead times.

\acknowledgments
The authors acknowledge the providers of IFS, MEPS, AROME Arctic, CERRA,
TITAN, UWC West and the static datasets, and the developers of Anemoi and
CorrDiff. We acknowledge the Destination Earth DE\_376 project
(Configurable Regional AI Modelling Capability) and its partners for access to
regional datasets. The Norwegian Meteorological Institute supported this work. Special thanks also to Manuel
Carrer (Norwegian Meteorological Institute) for providing continued scientific feedback on regional downscaling and the
Anemoi CERRA benchmark inference used in the evaluation.

Author contributions are as follows: Oph{\'e}lia Miralles conceived the study,
designed and assembled \atmomorph{}, developed the experiment-specific
software, ran the training and evaluation experiments, analysed the results,
prepared the figures and wrote the original manuscript. Anemoi supports the training of generative models such as diffusion and flow matching within a common framework \citep{lang2026flowmatching}. John Bj{\o}rnar
Bremnes provided scientific insights, guidance on the regional
downscaling evaluation and feedback on the manuscript. Aram Farhad Shafiq Salihi co-developed the multi-domain model
backbone in Anemoi. All authors reviewed and approved the manuscript.
The authors declare no conflicts of interest.

\datastatement
IFS and the regional analysis archives are held subject to their providers'
licences. CERRA is available through the Copernicus Climate Data Store
\citep{cerra2024}; public software interfaces are provided by Anemoi. The
feature implementation is developed in the Anemoi Core downscaling transport
branch at commit
\url{https://github.com/ecmwf/anemoi-core/tree/0050fcd978b5e1bfea9763620dceb54bbc223505},
and experiment-specific scripts are maintained at
\url{https://github.com/OpheliaMiralles/downscaling_flowmatch_transport/tree/807871ae9ee69d7dcfbd73e3e2869a8f68ee5cfc}.
Requests for derived source banks and
weights may be directed to the corresponding author.

\clearpage
\FloatBarrier
\begin{appendix}[A]
\appendixtitle{Optimization and implementation}
\configureappendix{A}
Optimization uses AdamW with learning rate $1.5\times10^{-5}$, 500 warm-up
updates, $\beta=(0.9,0.95)$, weight decay 0.1 and numerical tolerance
$10^{-7}$. Validation is evaluated every 250 updates. A model replica consumes
one complete 100,000-node trajectory sample per update; gradients are averaged
over the distributed model replicas. Sampling uses 20 Heun updates for every
reported endpoint ensemble.

Sampling from the training data is balanced across regional datasets and
sampling frequencies \citep{arampaper}, while missing targets are excluded from the loss through
Anemoi's imputer. For precipitation, the gradient loss is evaluated along the
local mesh edges, and the spectral term projects to a stride-eight subset of
the native grid, removes the spatial mean and compares normalized log-power
from a two-dimensional real Fourier transform.
\end{appendix}

\FloatBarrier
\begin{appendix}[B]
\appendixtitle{Control member selection, ranking at inference time}
\configureappendix{B}
\label{app:member-ranking}
\subsection{Individual-member assessment and candidate ranking at inference}
\label{sec:member-ranking}
\begin{figure}[ht!]
\centering
\includegraphics[width=0.98\linewidth]{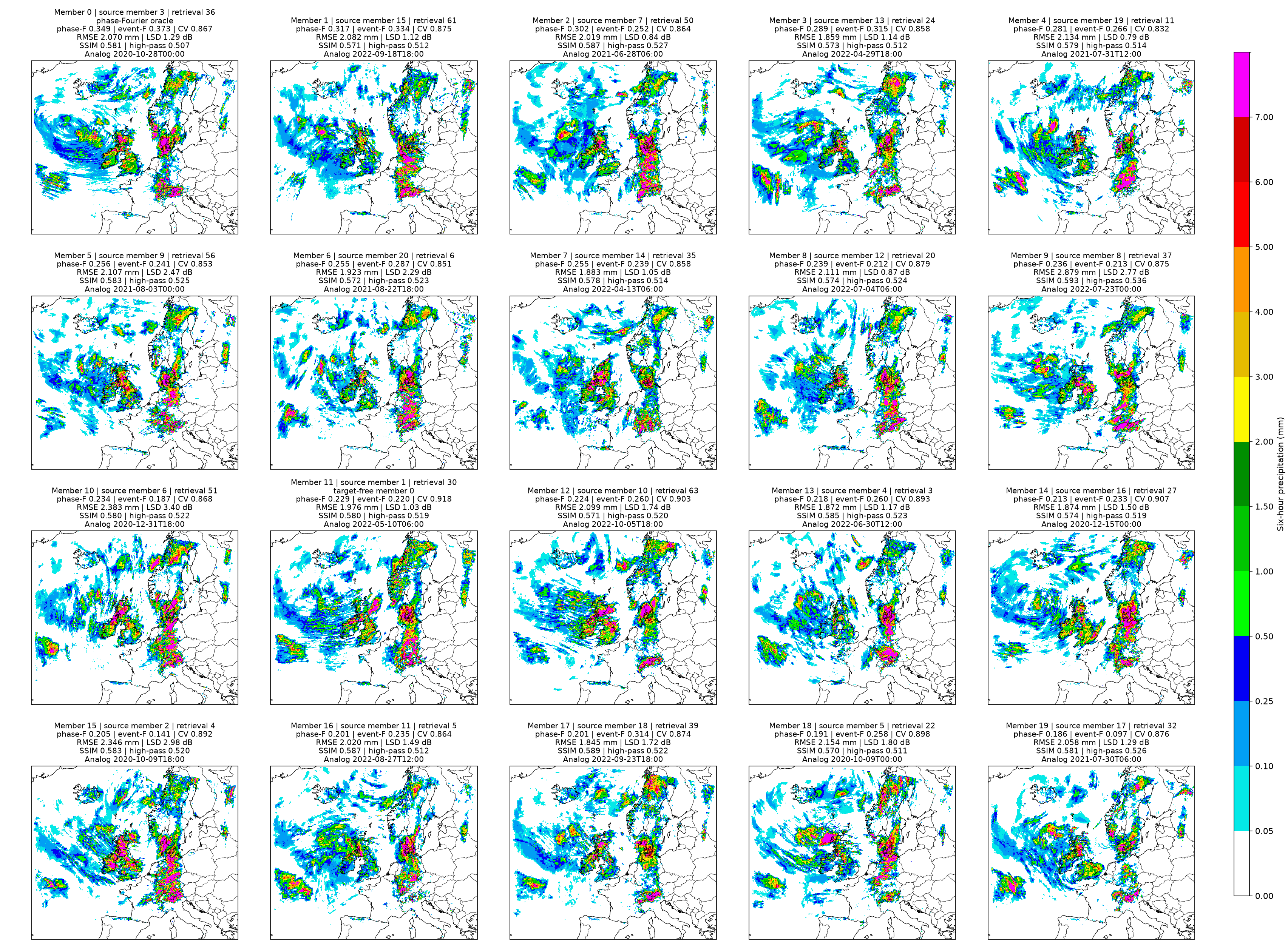}
\caption{Same case as in Figure~\ref{fig:uwc-members} displaying various scores in the plot title for every member. Members are sorted here by decreasing phase-aware Fourier correlation.}
\label{fig:uwc-members-all}
\end{figure}

Figure~\ref{fig:uwc-members} shows precipitation members obtained after
target-free retrieval, ranking, transport and reconstruction of 20 distinct
historical analogs for an event over western Europe. Member 3 gives the
clearest representation of the advected rain shield and narrow convective
band, although it is not ranked first by RMSE, LSD or CV. In particular, CV can identify a similarly heterogeneous precipitation field
without recognizing whether its structures occur in the correct place. Figure~\ref{fig:uwc-members-all} further illustrates why individual ensemble members are
difficult to place in a single useful order: the panels are arranged by
decreasing Phase-F (see Section~\ref{sec:precip-metrics}), which appears to be the only metric tested which scores Member 3 as the closest to regional target in the case represented in Figure~\ref{fig:uwc-members}. 

Over several test cases, we considered several target-based diagnostics, each of which favours a
different aspect of the field. RMSE combines errors in location and amplitude,
while log-spectral distance compares how variance is distributed across
spatial scales. Structural similarity (SSIM) measures local agreement in
intensity, contrast and structure, and its high-pass form gives more weight to
fine-scale features. Spectral-CV describes directional texture without locating the rain bands. Phase-aware Fourier correlation
retains spatial phase, making it sensitive to their position and
orientation, while the event-focused form emphasizes the precipitating part
of the domain. All of these diagnostics depend on the regional target and can only be
used for verification. Furthermore, in the cases inspected, none of the specific diagnostics provided a
fully satisfactory ordering of meteorological realism. At inference, the
regional target is unavailable, so these diagnostics cannot rank newly
generated members. The ranker below instead selects historical source
candidates before transport; its score is a proxy for residual agreement,
rather than a verified measure of the visual quality of a generated member.

For source selection at inference time, we train a target-free ranker
combining the global descriptor $e(x)$ with sparse atmospheric and
precipitation values sampled from the current context $c(x)$ and archived
candidates. The ranker is a 1.28-million-parameter dual-encoder MLP. A first (query)
encoder receives $e(x)$ together with 16 atmospheric factors and precipitation
extracted from $c(x)$ at a fixed set of 128 mesh nodes. The second encoder receives the
historical descriptor and the atmospheric and precipitation residuals stored
at the same nodes. Two-layer MLPs map the query and each candidate to
256-dimensional vectors, and their scaled dot product gives the ranking score.

The ranker is trained using the regional training data. For each of the 64 analog candidates (see Section~\ref{sec:retrieval}),
we calculate the RMS distance $d_i$ between the archived and true regional
residual over the same 128 nodes, 16 atmospheric factors and the precipitation
coordinate when it is available. These distances define the soft target distribution
\begin{equation}
\pi_i=
\frac{\exp(-d_i/0.15)}
{\sum_{j=1}^{64}\exp(-d_j/0.15)},
\end{equation}
and the predicted candidate scores are fitted to $\pi_i$ using 64-way
cross-entropy. At inference, the ranker only requires the current global state and
the training archive. The highest-scoring candidate is selected first, the
nearest candidate under $e(x)$ is retained when it is distinct, and the
remaining sources follow the learned ranking without duplication. Using a ranker reduced the mean residual distance of the first-ranked
candidate by approximately 20\% relative to retrieval with $e(x)$ alone. However, the ranker provides a joint score for all atmospheric variables and does
not explicitly reward the phase or location of precipitation structures. A future version could define the soft targets from a combination of
atmospheric residual distance and phase-aware precipitation scores, such as
Phase-F, Event-F or FSS. This would allow the ranker to favour analogs with
correctly located rain structures while retaining atmospheric agreement.

\end{appendix}

\FloatBarrier
\Needspace{10\baselineskip}
\begin{appendix}[C]
\appendixtitle{History-conditioned downscaling and regional trajectories}
\configureappendix{C}
\label{app:temporal}
\subsection{Experimental setup}
\label{sec:temporal}
We compare three tasks trained for the same number of updates to
assess whether matching short sequences of similar weather fields improves over using a
single historical analog state. The
1-to-1 model receives only the current global state, while the 2-to-1 and 3-to-1
models add one or two preceding global states and the corresponding analog history
to predict the same endpoint. The offsets follow each dataset's sampling
frequency: $(-2,-1,0)$ h for hourly data, $(-6,-3,0)$ h for UWC West and
$(-12,-6,0)$ h for six-hourly data, with no regional field supplied for the
query at time zero. All three models use 20,000 updates, 20 ensemble members,
20 Heun steps and the same decoder and test endpoints.
A separate 3-to-3 experiment generates three future regional states at the
native sampling frequency. Each member begins from three consecutive
high-resolution states belonging to one historical analog, while the query is
conditioned on the global forecast available at each future output time. No
future regional field is supplied. First- and second-difference terms in the
loss encourage a coherent evolution at the physical lead spacing.

\begin{figure}[htbp]
\centering
\includegraphics[width=\linewidth]{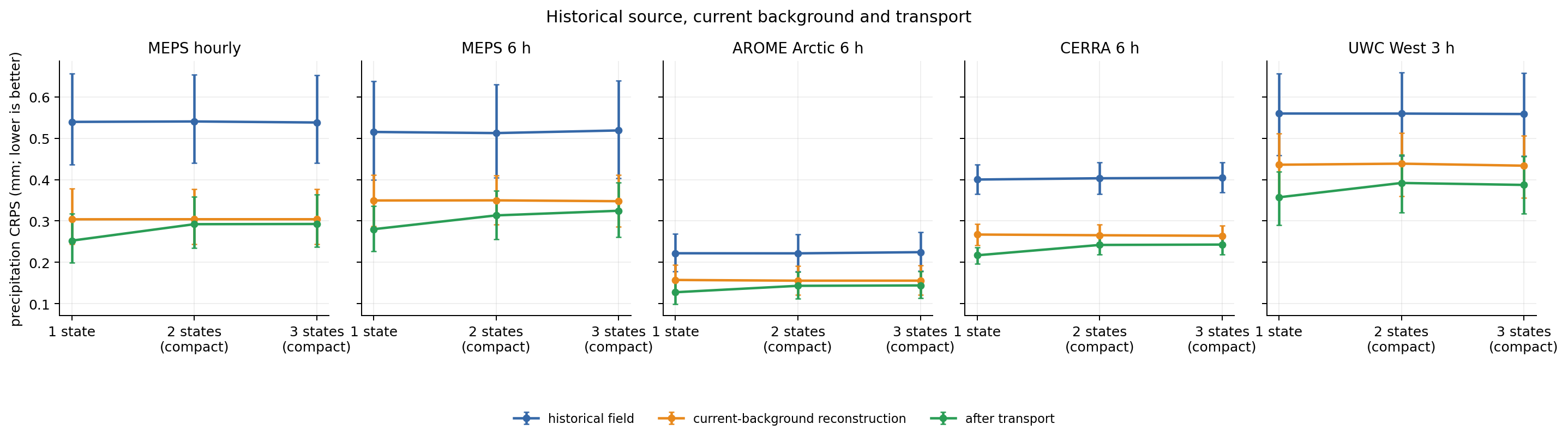}
\caption{Precipitation CRPS for the historical field, current-background
reconstruction and transported output in the five regional configurations with
precipitation. Within each panel, the three points compare the single-state
and two compact history-conditioned branches. Vertical bars show 95\%
confidence intervals obtained by resampling complete cases. Lower is better.}
\label{fig:crps-path}
\end{figure}

Figure~\ref{fig:crps-path} shows the same decomposition for the single-state and history-conditioned branches described in Appendix~\ref{sec:temporal}. The separation between the blue, orange and green curves is stable
across products: the analog supplies organized regional structure,
current-background reconstruction aligns the large-scale state, and transport
makes an additional case-dependent correction.

\subsection{Additional history does not improve endpoint downscaling}
The two compact history-conditioned models (see Appendix~\ref{sec:temporal}) preserve the benefit of
current-background reconstruction and transport, but their final ensembles are
about 12\% higher in CRPS than the single-state model
(Table~\ref{tab:history}). The single-state system performs best for every
regional dataset with precipitation, so additional input history does not
improve the matched endpoint in these configurations.

\begin{figure}[t]
\centering
\includegraphics[width=\linewidth]{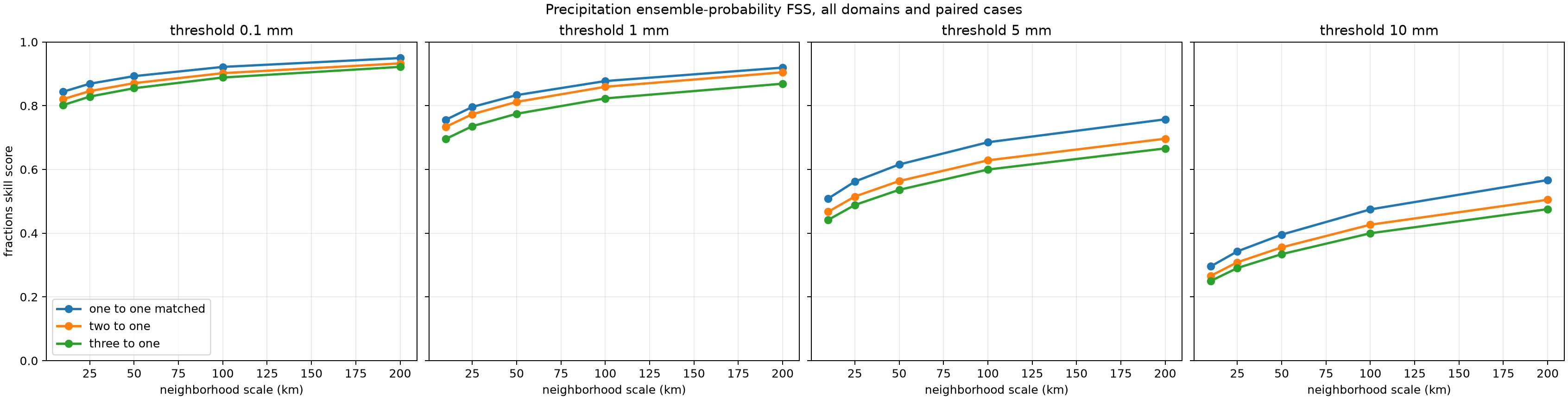}
\caption{Ensemble-probability FSS for four precipitation thresholds and five
neighbourhood sizes, averaged across the five regional configurations with
precipitation. Higher is better.}
\label{fig:fss}
\end{figure}

FSS produces the same ordering across spatial scales
(Figure~\ref{fig:fss}) for precipitation. The single-state downscaler has the highest mean FSS for
every precipitation threshold and neighbourhood size, so the additional input
states do not produce a more focused endpoint ensemble.

\begin{table}[t]
\centering\tablefont
\begin{tabularx}{\linewidth}{@{}L{4.0cm}YYY@{}}
\toprule
Endpoint input & Historical field & Historical residuals on current global background & Transported \\
\midrule
1 state $\rightarrow$ 1 endpoint & 0.45 & 0.30 & \textbf{0.25} \\
2 states $\rightarrow$ 1 endpoint & 0.45 & 0.30 & 0.28 \\
3 states $\rightarrow$ 1 endpoint & 0.45 & 0.30 & 0.28 \\
\bottomrule
\end{tabularx}
\caption{Mean precipitation CRPS across the evaluated tasks.}
\label{tab:history}
\end{table}

\subsection{Qualitative extension to forecast-conditioned regional trajectories}
The 3-to-3 model produces three future regional states using the historical
high-resolution analog sequence and the global forecast valid at each output
time (see Appendix~\ref{sec:temporal}). Figure~\ref{fig:trajectory} follows one
UWC West member at +3, +6 and +9~h. The cyclone and frontal precipitation
evolve with the wind field, and the output remains continuous on the regional
grid. This selected example illustrates forecast-conditioned regional
trajectory generation; lead-dependent skill is not evaluated here.

\begin{figure}[t]
\centering
\includegraphics[width=\linewidth]{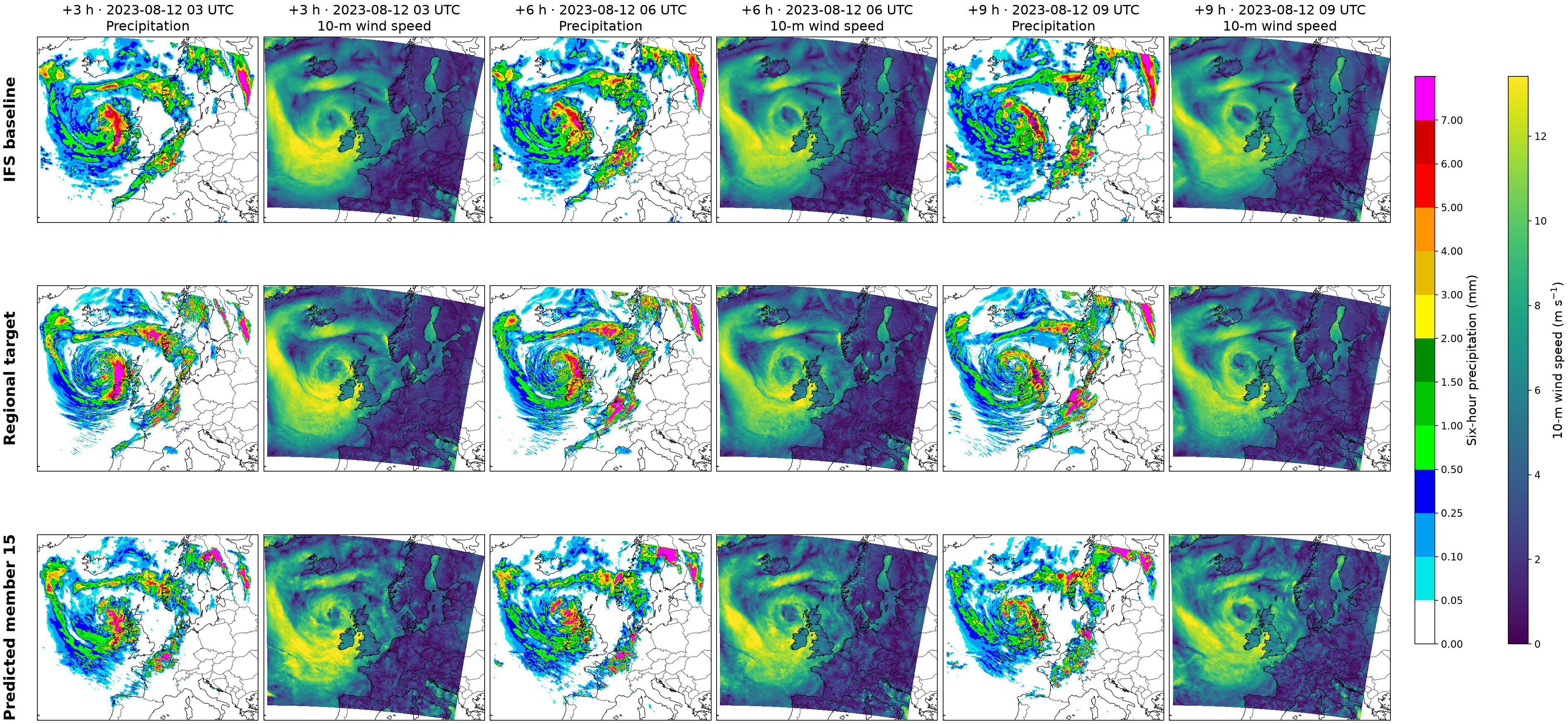}
\caption{Qualitative 3-to-3 UWC West rollout. Columns are +3, +6 and +9~h;
left panels show six-hour precipitation and right panels show 10-m wind speed.
Within each variable, rows show the global forecast, regional target and a
retrospectively selected illustrative member.}
\label{fig:trajectory}
\end{figure}

\end{appendix}

\clearpage
\FloatBarrier
\bibliographystyle{ametsocV6}
\bibliography{bibli}
\end{document}